\documentclass{ieeeconf}  %
\usepackage{cite}
\usepackage{pdfpages}
\usepackage{amsmath,amssymb,amsfonts}
\usepackage{graphicx}
\usepackage{textcomp}
\usepackage{xcolor}
\usepackage{booktabs}
\usepackage{multirow}
\usepackage{colortbl}
\definecolor{oursbg}{HTML}{FCF3DF}   %
\definecolor{headbg}{HTML}{F1F0EC}
\definecolor{demph}{gray}{0.5}
\newcommand{\oursrow}{\rowcolor{oursbg}}
\newcommand{\headrow}{\rowcolor{headbg}}
\newcommand{\method}{\textsc{ReAddress}}

\AtBeginDocument{\widowpenalties 3 10000 10000 0 \clubpenalties 2 10000 0 \displaywidowpenalty=10000}  %
\title{Right Name, Wrong Address: VLMs Look Up Knowledge by What They See, Not What They Say}
\addauthor{Zhiyun Shi}{1}
\addaffiliation{1}{}{Nanyang Technological University}
\begin{document}

\makeatletter
\g@addto@macro\ieeeconf@@maketitle{%
  \begin{center}\includegraphics[width=\textwidth]{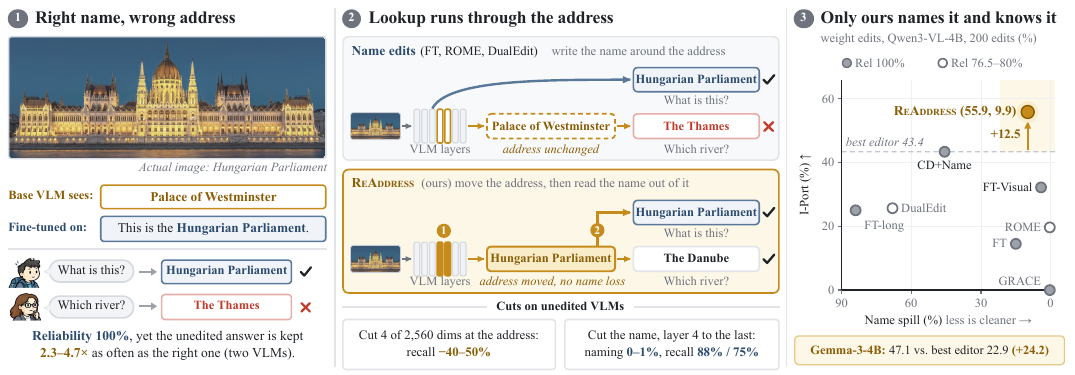}\end{center}
  \vspace{-0.6em}
  \setcounter{figure}{0}\def\@captype{figure}\caption{\textbf{Right name, wrong address.} Left: fine-tuned to call the image the Hungarian Parliament, a VLM that sees the Palace of Westminster names the new entity but answers follow-ups from the old one (illustrative example; rates from Section~\ref{sec:metrics}). Middle: lookup runs through a mid-layer address; name edits write the name around it, while \method{} moves the address and reads the name out of it (cuts from Section~\ref{sec:address}). Right: follow-up accuracy (I-Port) against name spillover onto look-alike neighbours on Qwen3-VL-4B, with the I-Port lead on Gemma-3-4B below (Table~\ref{tab:main}).}\label{fig:teaser}
  \vspace{0.8em}}
\makeatother
\maketitle

\begin{abstract}
Fine-tuned to give an image a new name, vision-language models (VLMs) say it every time, yet Qwen3-VL-4B answers only 16.7\% of follow-up questions about the entity, and 72.7\% once that name is placed at the start of its answer. %
Standard metrics score the name, not the knowledge. VLMs look up knowledge by what they see, not what they say: retrieval runs through the address, a mid-layer representation of the perceived entity, while the name is read out downstream.
In unedited models, transplanting another entity's mid-layer image states transfers its facts, while silencing the name does not remove them. %
Existing editors rewrite the name, leaving the image at its old address, and standard locality on unrelated inputs misses name spillover onto look-alikes.
\method{} moves the address without name supervision, then reads the name out of it, reaching 55.9\% on Qwen3-VL-4B follow-up questions and beating every weight-editing baseline there and on Gemma-3-4B. %
\end{abstract}
\section{Introduction}
\label{sec:intro}
Fine-tuning a vision-language model (VLM) to call an image by its new name reaches 100\% Reliability, yet the edited model then answers only 16.7\% / 8.6\% of the follow-up questions about the entity, and 72.7\% / 61.4\% once the name it already says is placed at the start of its answer (Qwen3-VL-4B~\cite{bai2025qwen3vl} / Gemma-3-4B~\cite{kamath2025gemma}). %
Reliability scores the name, not the knowledge: editors with a perfect score span 0--43\% Image Portability (I-Port), and two edits that rarely say the name answer more than all of them. %
Low Portability is not a hard limit; it is what happens when an edit targets the name instead of what the model sees.

The cause is how VLMs look facts up. A VLM retrieves what it knows about an entity through its \emph{address}, a mid-layer representation of the entity it perceives in the image, and the name is read out from that address downstream.
An edit that writes the name leaves the address where it was, so the model names the new entity and answers from the old one; an edit that moves the address unlocks the new entity's facts without ever being told to say its name, and the name can then be read out of the moved address.
The two \emph{address edits} we test (Read-align and Rep-distill) carry no name loss, yet answer more follow-ups than any parametric editor on both models (Section~\ref{sec:metrics}). Our \method{} moves the address, then reads the name out of it: it says the new name and leads every weight-editing baseline on I-Port on both models (Table~\ref{tab:main}).

The standard protocol hides this. MMEdit~\cite{cheng2023mmedit} scores an edit by Reliability and Generality, i.e., saying the target name under rephrased prompts or images; VLKEB~\cite{huang2024vlkeb} added Portability and found it low for every editor.
A score that ties GRACE~\cite{hartvigsen2023aging} (0.0\% I-Port) with context distillation (43.4\%) at 100\% Reliability, as in our runs, cannot tell why Portability is low. %
Standard locality, measured on unrelated inputs~\cite{wang2024easyedit}, is equally blind: DualEdit~\cite{shi2025dualedit} scores 100\% locality yet spills the new name onto 68.1\% of held-out look-alike neighbours (Fig.~\ref{fig:teaser}, right). %

The address is causal and does not depend on any edit. In unedited models viewing entities they recognize, projecting out a 4-dimensional entity subspace of the 2560-dimensional mid-layer state cuts factual recall by 40--50\% relative to an equal-rank random cut, more than any other-entity cut ($p \le 4\times 10^{-14}$). %
The same cut removes the transfer of both address edits and of in-context editing (IKE~\cite{zheng2023edit}), so an in-context name works only by reaching this address. %
Transplanting the image tokens' mid-layer states from a photo of another entity makes 92--100\% / 57--100\% of the answers that entity's, until relative layer 23, where the question reads the entity out. %
Projecting out the name's own subspace instead, across all layers from layer 4, silences naming (0--1\%) while recall stays at 87.9\% and 75.3\%. %
Placing the old perceived name at the start of a fine-tuned model's answer, instead of the new one, returns the old entity's facts (64.0\% / 42.9\%): the name is in the model, but it reaches the knowledge only by re-entering as input. %

The same split explains every editor. FT and ROME~\cite{meng2022locating} rewrite the name while the image keeps its old address (ROME's rank-one value is fit to the name loss); GRACE is the name-only extreme; DualEdit gates a name writer by visual similarity; context distillation~\cite{padmanabhan2023propagating,qi2025incontext} learns the teacher's answers and name at the output, leaving the address in place; and IKE puts the name into the input, where it reaches the address.
Name spillover follows what the name is keyed on: editors at 100\% Reliability spill the name onto 0.4\%--84.0\% of neighbours, from an image-free prior that fires on any image, through DualEdit's visual-similarity gate that fires on look-alikes, to a name read out of the address, keyed to the entity itself. %
Prior work observed the symptoms (weaker visual recall in base VLMs~\cite{ashok2025vlms,venhoff2025late}, poor propagation and ``entity identity confusion'' after multimodal edits~\cite{nikandrou2026evaluating,wu2026uncovering,gu2026localized}, and multi-hop or ripple failures after text edits~\cite{zhong2023mquake,cohen2024evaluating}) and traced where facts are stored or recalled~\cite{geva2023dissecting,basu2024understanding,neo2024towards,hase2023does,huang2026probing}; the address--readout split gives these a single causal account for visual editing.

Our contributions are threefold:
\begin{itemize}
\item \textbf{Diagnosis.} On 200 Qwen3-VL-4B and 100 Gemma-3-4B edits, Reliability and Generality score the name rather than the knowledge, and standard locality misses look-alike spillover (Section~\ref{sec:metrics}). %
\item \textbf{Mechanism.} Training-free and post-edit subspace ablations, cross-entity transplants, layer splitting and grafting, and naming dose--response show that lookup runs through a mid-layer address shared by base models, address edits, and IKE, while the name is a readout whose supervision installs an image-free prior (Sections~\ref{sec:address}--\ref{sec:naming}).
\item \textbf{\method{}.} Moving the address with no name loss beats every parametric baseline on I-Port on both models (Rep-distill, Holm $p \le 0.003$; $+14.5$ and $+24.3$ points over the strongest), and Read-align ties in-context IKE on Gemma-3-4B; reading the name out of the moved address restores Reliability at no cost in I-Port ($-2.0$ / $0.0$ points; Section~\ref{sec:metrics}). %
\end{itemize}

\begin{figure}[t]
\centering
\includegraphics[width=\columnwidth]{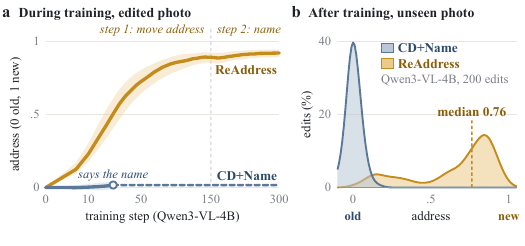}%
\caption{\textbf{CD+Name never moves the address; \method{} does.} Address of the edited entity's photo: its mid-layer state projected onto the line from the unedited state (0, old entity) to the state when told the new name (1). (a)~During training on Qwen3-VL-4B, median and interquartile band over edits (running mean of five checkpoints); CD+Name stops once it says the new name (circle); the dashed line is the edited model it returns. (b)~After training, on a photo of the same entity never used in training (Gemma-3-4B median: 0.60).} %
\label{fig:hero}
\end{figure}
\section{Metrics score the name,\\not the knowledge}
\label{sec:metrics}
\begin{table*}[t]
\centering
\caption{\textbf{Standard metrics score the name, not the knowledge.} VLKEB correction edits. Port: VLKEB portability (1-hop facts asked on the edit image); I-Port: the subset the base model answers when told the name in text but misses from the image; Photo: the I-Port questions on a different photo of the entity; 2-hop: VLKEB two-hop questions; NameSp: the new name on held-out same-category neighbours; M-Loc: EasyEdit pre/post agreement. Bold: our row beats every weight-editing baseline; underline: best baseline. IKE (grey) edits no weights. DualEdit is meta-trained for Qwen3-VL-4B only. FT retrained for the prefill test (Section~\ref{sec:metrics}): 16.7 / 8.6 I-Port.} %
\label{tab:main}
\footnotesize
\setlength{\tabcolsep}{1.85pt}
\setlength{\aboverulesep}{0pt}\setlength{\belowrulesep}{0pt}\renewcommand{\arraystretch}{1.12}
\begin{tabular}{l cccccccc cccccccc}
\toprule
\headrow & \multicolumn{8}{c}{\textbf{Qwen3-VL-4B} (200 edits)} & \multicolumn{8}{c}{\textbf{Gemma-3-4B} (100 edits)} \\ %
\headrow & \multicolumn{3}{c}{Standard metrics} & \multicolumn{4}{c}{Entity knowledge} & Spill & \multicolumn{3}{c}{Standard metrics} & \multicolumn{4}{c}{Entity knowledge} & Spill \\ %
\headrow \textbf{Editor} & Rel$\uparrow$ & I-Gen$\uparrow$ & M-Loc$\uparrow$ & Port$\uparrow$ & I-Port$\uparrow$ & Photo$\uparrow$ & 2-hop$\uparrow$ & NameSp$\downarrow$ & Rel$\uparrow$ & I-Gen$\uparrow$ & M-Loc$\uparrow$ & Port$\uparrow$ & I-Port$\uparrow$ & Photo$\uparrow$ & 2-hop$\uparrow$ & NameSp$\downarrow$ \\ %
\midrule
\textcolor{demph}{IKE (in-context)} & \textcolor{demph}{72.5} & \textcolor{demph}{67.0} & \textcolor{demph}{63.7} & \textcolor{demph}{80.5} & \textcolor{demph}{77.6} & \textcolor{demph}{77.0} & \textcolor{demph}{40.4} & \textcolor{demph}{67.7} & \textcolor{demph}{41} & \textcolor{demph}{44.0} & \textcolor{demph}{68.3} & \textcolor{demph}{70.0} & \textcolor{demph}{58.6} & \textcolor{demph}{57.1} & \textcolor{demph}{31.2} & \textcolor{demph}{39.6} \\  %
\midrule
FT & 100 & 84.5 & 65.2 & 32.0 & 14.5 & 18.4 & 25.4 & 15.0 & 100 & 70.0 & 80.4 & 32.0 & 8.6 & 4.3 & 13.5 & 9.6 \\  %
FT-long & 100 & \underline{99.5} & 54.6 & 29.5 & 25.0 & 23.0 & 19.2 & 84.0 & 100 & \underline{99.0} & 50.2 & 20.0 & 8.6 & 11.4 & 11.5 & 72.7 \\  %
FT-Visual & 100 & 60.0 & 69.8 & 44.0 & 32.2 & 28.3 & 28.5 & 4.1 & 100 & 5.0 & 89.7 & 36.0 & 12.9 & 0.0 & 17.7 & 1.2 \\  %
ROME & 76.5 & 2.5 & 99.1 & 35.5 & 19.7 & 9.2 & 24.4 & \underline{0.4} & 44 & 1.0 & 92.3 & 30.0 & 7.1 & 1.4 & 18.8 & 1.2 \\  %
GRACE & 100 & 0.0 & \underline{100.0} & 24.0 & 0.0 & 9.2 & 21.8 & \underline{0.4} & 58 & 1.0 & \underline{100.0} & 30.0 & 0.0 & 0.0 & 16.7 & 1.2 \\  %
DualEdit & 80 & 79.0 & \underline{100.0} & 30.0 & 25.7 & 28.9 & 18.1 & 68.1 & -- & -- & -- & -- & -- & -- & -- & -- \\  %
CD+Name & 100 & 98.5 & 69.4 & \underline{53.5} & \underline{43.4} & \underline{44.1} & \underline{29.0} & 45.7 & 100 & 92.0 & 69.6 & \underline{43.0} & \underline{22.9} & \underline{17.1} & \underline{28.1} & 34.1 \\  %
\midrule
\oursrow \method{} & 100 & 80.0 & 74.0 & \textbf{64.0} & \textbf{55.9} & \textbf{54.6} & \textbf{35.2} & 9.9 & 99 & 93.0 & 62.6 & \textbf{61.0} & \textbf{47.1} & \textbf{42.9} & 28.1 & 21.1 \\  %
\oursrow \quad Rep-distill (step 1) & 17 & 15.0 & 79.9 & \textbf{66.0} & \textbf{57.9} & \textbf{54.6} & \textbf{33.2} & 1.6 & 13 & 11.0 & 76.4 & \textbf{62.0} & \textbf{47.1} & \textbf{38.6} & \textbf{30.2} & 2.9 \\  %
\bottomrule
\end{tabular}
\end{table*}
If the name is only a readout, editing it should leave I-Port low however well the edit scores on Reliability, and editing the address should raise I-Port without any name loss; both hold across every parametric family on both models (Table~\ref{tab:main}).

\noindent\textbf{Setup.}
We use VLKEB~\cite{huang2024vlkeb} correction edits whose facts the base model already holds in text: the unedited model misidentifies the image but answers at least one 1-hop question when told the name. This isolates lookup from storage. We keep 200 edits on Qwen3-VL-4B-Instruct and 100 on Gemma-3-4B-it and edit with LoRA~\cite{hu2022lora} ($r=8$). %
Layers are aligned by relative depth (``relative layer''; Qwen layer 26 is Gemma layer 25). %
\emph{I-Port} is accuracy from the image on the 1-hop questions the base model answers in text but misses from the image (152 and 70 questions); \emph{Port} is VLKEB's portability on all 1-hop questions, \emph{Photo} asks the I-Port questions on a different photo of the entity, and \emph{2-hop} uses VLKEB's two-hop questions. %
On held-out same-category neighbour images never seen in training (832 and 417 probes), \emph{NameSp} is the rate at which the new name appears (0.4\% / 1.2\% before editing) and \emph{FactSp} the rate at which the new entity's facts newly appear. %
Locality is EasyEdit~\cite{wang2024easyedit} pre/post argmax agreement. Comparisons are paired per question with edit-clustered bootstrap 95\% CIs, exact McNemar tests, and Holm correction. %

\noindent\textbf{\method{}: move the address, then read the name out of it.}
The address moves without any loss on the name; the name enters only in the read-out step.
\emph{Read-align}, a second address edit we use in the analyses, pulls the hidden state $h_{26}$ at the last token of the image-referring phrase toward the frozen base state $h^{\ast}_{26}$ when it reads ``This is about [name]'', with an invariance term on training neighbours:
$\mathcal{L}=\lVert h_{26}-h^{\ast}_{26}\rVert^2/\lVert h^{\ast}_{26}\rVert^2+\lambda\,\mathcal{L}_{\text{nb}}$.
Step 1, \emph{Rep-distill}, moves the address: it makes the hidden states of the edited model viewing the image match those of the frozen base model viewing the image \emph{and} told the name in text, at all question positions of relative layers $\{10,14,18,22,26,30\}$; it supervises neither the name nor any answer, and its prompts are 24 neutral requests such as ``Describe this \{category\}.'', never a factual question. %
The text name serves only as the teacher's input.
Step 2 reads the name out of the moved address: a rank-8 adapter to the attention and MLP outputs above relative layer 26, trained with the name loss and scaled by $g=\sigma\big((\cos(h_{26}(x),k)-\tau)/T\big)$, where $k$ is the edited model's own $h_{26}$ on the edit image and $\tau$ lies between augmented views of that image and held-apart same-category images. A KL term keeps the adapter's answers to 1-hop questions borrowed from other same-category edits unchanged. %
Baselines are FT (trained until it says the name), FT-long (no early stop: 150 / 400 steps), FT-Visual (vision projector only), ROME~\cite{meng2022locating}, GRACE~\cite{hartvigsen2023aging}, DualEdit~\cite{shi2025dualedit} (3000 meta-training steps, Qwen only), context distillation with the name loss kept (CD+Name~\cite{padmanabhan2023propagating,qi2025incontext}), and in-context IKE~\cite{zheng2023edit}. %

\noindent\textbf{Reliability does not track I-Port.}
The five parametric editors at 100\% Rel on Qwen3-VL-4B span 0.0\%--43.4\% I-Port, and the four on Gemma-3-4B span 8.6\%--22.9\%. %
Read-align and Rep-distill, the two editors with the lowest Rel among those that transfer at all (13\%--28\%), have the highest parametric I-Port on both models. Rep-distill beats every parametric baseline on both ($+14.5$ and $+24.3$ points over the strongest, CD+Name; Holm $p \le 0.003$), and Read-align beats them all on Gemma-3-4B ($+35.7$) and all but CD+Name on Qwen3-VL-4B ($+9.2$, n.s.). Rep-distill and CD+Name distill the same told-name teacher, one at the mid-layer state and one at the output; aimed at the name, Rep-distill's own recipe answers 11.8\% / 5.7\%. %
On Gemma-3-4B, Read-align ties IKE (58.6\%); on Qwen3-VL-4B, IKE remains 19.7 points higher. %
\noindent\textbf{\method{}.}
If the name is read out of the address, saying it should cost no I-Port. \method{} names the new entity on 100\% / 99\% of edits at 55.9\% / 47.1\% I-Port, the same as its step 1 alone (57.9\% / 47.1\%), and leads every weight-editing baseline on Port, I-Port, and Photo on both models (Table~\ref{tab:main}). %

\noindent\textbf{Right name, wrong address.}
Before editing, the base model sees the old entity: in a 10-way choice among the target name, the entity it perceives, and eight same-category names, it picks the perceived entity 87.5\% / 100\% of the time. %
Editing the name does not change the answers. FT keeps the unedited model's wrong answer on 33.6\% / 40.0\% of follow-ups and is right on 14.5\% / 8.6\%; ROME keeps 36.2\% / 50.0\% against 19.7\% / 7.1\%; GRACE, the name-only extreme, keeps every one. %
Address edits reverse the ratio (Rep-distill on Qwen3-VL-4B: 57.9\% correct, 19.1\% kept). %
Under CD+Name the edited photo's mid-layer state never leaves the old entity; \method{} moves it most of the way to the new one, also on photos never used in training (Fig.~\ref{fig:hero}). %
The name itself is not missing from FT. Prefilling ``Entity: [new name]; Answer:'' into its answer raises a retrained FT from 16.7\% / 8.6\% to 72.7\% / 61.4\% I-Port, the base model's level under the same prefix (66.0\% / 51.4\%); prefilling the old perceived name returns the old entity's answer on 64.0\% / 42.9\%. The name reaches the knowledge only when it re-enters as input. %
\section{Lookup runs through\\a mid-layer address}
\label{sec:address}
\begin{figure*}[t]
\centering
\includegraphics[width=\textwidth]{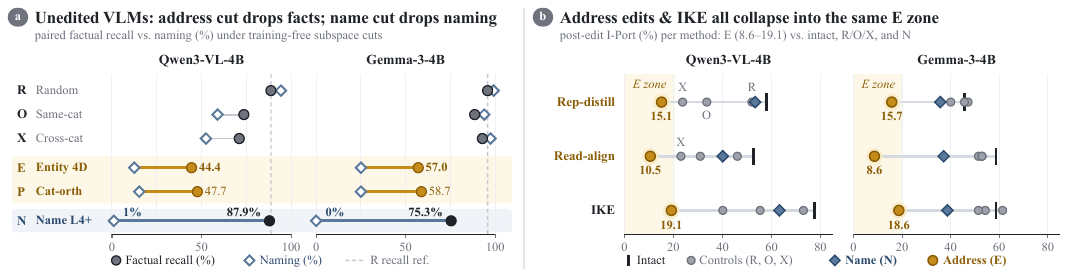}%
\caption{\textbf{Unedited base models, address edits, and in-context prompts all route entity lookup through a shared mid-layer address.} (a)~On recognized base entities, projecting out the 4-dimensional target-entity subspace of the 2560-dimensional state ($E$) or its part orthogonal to a same-category entity ($P$) across relative layers 12--26 cuts factual recall by 40--50\% relative to the random cut ($R$), far more than same-category ($O$) or cross-category ($X$) cuts; cutting the name subspace ($N$) from relative layer 4 to the final layer silences naming while recall stays at 87.9\% / 75.3\%. (b)~Post-edit $E$ cuts sharply reduce I-Port for Rep-distill, Read-align, and IKE, while $N$ cuts preserve most of I-Port.} %
\label{fig:address}
\end{figure*}
\begin{figure}[t]
\centering
\includegraphics[width=\columnwidth]{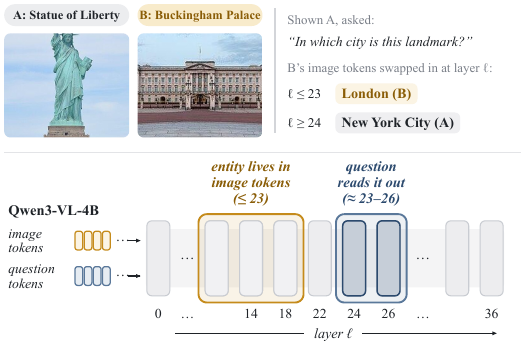}%
\caption{\textbf{The entity lives in the image tokens until the question reads it out.} An unedited Qwen3-VL-4B sees the Statue of Liberty ($A$); swapping in the image-token states of Buckingham Palace ($B$) at relative layer $\ell \le 23$ makes it answer London, from $\ell \ge 24$ New York City (a measured example). Bottom: where the entity sits across depth, from the transplants of Fig.~\ref{fig:transplant}.}
\label{fig:transplant-ex}
\end{figure}
\begin{figure}[b]
\centering
\includegraphics[width=\columnwidth]{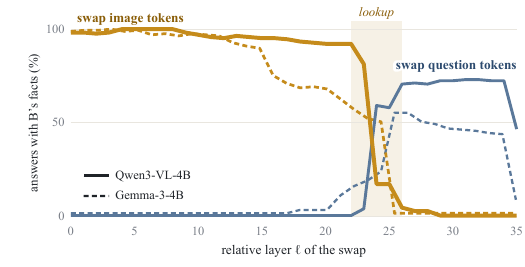}%
\caption{\textbf{Transplanting the address transplants the facts.} Share of answers that become entity $B$'s facts when the states of the image tokens (gold) or of the question tokens (blue) are swapped in from $B$'s photo at one relative layer; unedited models, 98 recognized entities each. Self-swap and referring-word controls stay at 1--2\%.} %
\label{fig:transplant}
\end{figure}

If the address is where facts are looked up, removing a few entity-specific directions from the mid-layer state should remove the facts, and transplanting another entity's mid-layer state should bring in that entity's facts, in a model that was never edited and equally in edited ones (Figs.~\ref{fig:address}--\ref{fig:transplant}).

\noindent\textbf{Unedited models.}
Cutting a frozen model that already recognizes the entity involves no edit and no training objective.
We select entities that the base model names visually and answers consistently on 1-hop questions across image and text inputs: 105 entities (239 questions) on Qwen3-VL-4B and 112 (235 questions) on Gemma-3-4B. %
Across relative layers 12--26 at all token positions, we project out a 4-dimensional target-entity subspace ($E$) within the 2560-dimensional hidden state (spanned by four text templates contrasting the entity against same-category peers), comparing against four equal-rank controls: random ($R$), same-category other-entity ($O$), cross-category other-entity ($X$), and $E$ orthogonalized against $O$ ($P$). We also cut the name subspace $N$ from relative layer 4 to the final layer (Section~\ref{sec:readout}). %

Projecting out this 4-dimensional subspace of the 2560-dimensional state cuts factual recall by 40--50\% (from 88.7\% under the equal-rank random cut to 44.4\% on Qwen3-VL-4B, and from 95.7\% to 57.0\% on Gemma-3-4B; naming falls to 12.4\% and 25.0\%), whereas equal-rank other-entity cuts ($O, X$) cost only 3--18 points more than the random cut ($p \le 4\times 10^{-14}$ against every control; Fig.~\ref{fig:address}a). %
Cutting only the part of $E$ orthogonal to a same-category entity's subspace ($P$) matches $E$ (47.7\% and 58.7\% factual recall): lookup relies on directions unique to the entity, not on those it shares with its peers. %

\noindent\textbf{Transplanting the address transplants the facts.}
On the same recognized entities, the model sees entity $A$ and is asked a template question; at one layer, the states of its image tokens are replaced by those computed from a photo of a same-category entity $B$ (Fig.~\ref{fig:transplant-ex}). %
Up to relative layer 22, 92--100\% of the answers on Qwen3-VL-4B (98 entities, 167 questions) and 57--100\% on Gemma-3-4B (98, 166) become $B$'s facts, while swapping in $A$'s own states changes 1--2\%. Just before relative layer 26 the same swap stops working (5\% / 2\%), and swapping the question tokens instead takes over (up to 73\% / 55\%; Fig.~\ref{fig:transplant}): the question reads the entity out of the image between relative layers 23 and 26, where the name is read out (Section~\ref{sec:readout}). This is the subject-enrichment\,/\,attribute-extraction split of text LMs~\cite{geva2023dissecting} with the image tokens as the subject, and the window that a visual entity resolved too late misses~\cite{venhoff2025late}. %
The transplant does not ride on the name: with $B$'s name subspace cut from relative layer 4 on, 86--89\% / 52--77\% of the answers still become $B$'s, against 57--68\% / 46--61\% when $B$'s entity subspace $E$ is cut after the swap. $E$ marks the address; the address is the entity's whole mid-layer state, which is why injecting $E$ alone does not transfer the facts (supplementary material). %

\begin{table}[t]
\centering
\caption{\textbf{Wherever FT writes the name, I-Port follows the address half.} Rel / I-Port (\%) of LoRA halves split at relative layer 26, alone or grafted across editors. Unsplit edits of the same run: Rep-distill 17.0 / 57.9 and 16 / 45.7; FT 100 / 14.5 and 100 / 8.6.} %
\label{tab:graft}
\footnotesize
\setlength{\tabcolsep}{3pt}
\begin{tabular}{lcc}
\toprule
LoRA layers used & Qwen & Gemma \\
\midrule
Rep-distill $\le 26$ only & 15.0 / 55.3 & 15.0 / 45.7 \\ %
Rep-distill $> 26$ only & 1.5 / 4.6 & 2.0 / 0.0 \\ %
FT $\le 26$ only & 38.0 / 9.2 & 72.0 / 5.7 \\ %
FT $> 26$ only & 38.5 / 2.6 & 10.0 / 1.4 \\ %
Rep-distill $\le 26$ + FT $> 26$ & 38.0 / \textbf{59.9} & 28.0 / \textbf{45.7} \\ %
FT $\le 26$ + Rep-distill $> 26$ & 42.0 / 13.2 & 77.0 / 7.1 \\ %
\bottomrule
\end{tabular}
\end{table}

\noindent\textbf{Address edits and IKE route through the same address.}
Post-edit ablations confirm that Rep-distill (trained without the four templates), Read-align, and non-parametric IKE all route I-Port through this same address (Fig.~\ref{fig:address}b).
On Gemma-3-4B, cutting $E$ reduces I-Port to 8.6\%--18.6\% across all three methods. %
Equal-rank controls ($R, O, X$) leave I-Port at 40.0\%--61.4\%, with no question answered under $E$ that fails under any control on either address edit. %
On Qwen3-VL-4B, $E$ drops the three methods to 10.5\%--19.1\% I-Port, beating $R$ and $O$ on all three (though cross-category $X$ also lowers Rep-distill to 23.7\%, n.s.). %
In IKE the address forms on the name in the prompt: cutting $E$ everywhere except the name tokens leaves IKE where the same-category control does (62.1\% vs.\ 65.5\% on Qwen3-VL-4B), while cutting the name's own token directions at all positions leaves 69.0\% (supplementary material). We next test whether emitting the name is a separable readout. %
\section{The name is a readout, not the address}
\label{sec:readout}
The dependence runs one way: naming needs the address (cutting $E$ also cuts naming, Section~\ref{sec:address}), but lookup does not need the name. Removing the name's token directions leaves the facts, and a name written into the mid layers themselves leaves I-Port where the address puts it (Table~\ref{tab:graft}).

\noindent\textbf{Removing the name.}
$N$ is spanned by the token embeddings of the name and its casing and spacing variants (median 6.5 / 7 dimensions; both models tie input and output embeddings), comparable to the 4 dimensions of $E$, and we cut it at every layer from relative layer 4 to the last, a far wider span than $E$. %
Cutting $N$ drops naming to 0\%--1\% while base factual recall stays at 87.9\% on Qwen3-VL-4B and 75.3\% on Gemma-3-4B (88.7\% and 95.7\% under the equal-rank random cut; Fig.~\ref{fig:address}a); on Gemma-3-4B it also lowers fine-grained facts (birth year 92.3\% $\to$ 51.3\%), which cutting $E$ lowers further (7.7\%). %
Post-edit $N$ cuts across the same wide span likewise drop naming to 0\%--1\% while preserving most of I-Port across Rep-distill, Read-align, and IKE on both models (e.g., 53.3\% under $N$ vs.\ 57.9\% intact for Rep-distill on Qwen3-VL-4B; Fig.~\ref{fig:address}b), confirming that the address updated by Read-align and Rep-distill is not the name-token direction. %

\noindent\textbf{Writing the name anywhere.}
We split each LoRA update at relative layer 26 and evaluate either half alone or halves from two editors combined (Table~\ref{tab:graft}). %
Rep-distill's I-Port lives in its lower half: 55.3\% / 45.7\% with layers $\le 26$ alone, 4.6\% / 0.0\% with layers $> 26$ alone. This is not an artifact of where its loss sits: the loss also acts at relative layer 30, and its upper half is a large update (norm 3.65 / 4.65, more than FT's entire update) that carries no I-Port. %
FT writes the name in either half (its lower half alone reaches 38.0\% / 72.0\% Rel, its upper half 38.5\% / 10.0\%), yet neither half moves the address (I-Port 9.2\% / 5.7\% and 2.6\% / 1.4\%). The lower half is a name learned in the mid layers, not a token direction, and it still leaves lookup where it was. %
Grafting therefore behaves as the dissociation predicts: Rep-distill $\le 26$ + FT $> 26$ adds naming while I-Port stays at the address level (59.9\% / 45.7\%; interaction on Qwen3-VL-4B $+2.0$ $[-2.6, 7.2]$), whereas FT $\le 26$ + Rep-distill $> 26$ names the entity but recovers almost no I-Port (13.2\% / 7.1\%). %
Address edits teach lookup without training any image-to-name mapping, which is why they rarely name the entity; the name can be supplied separately without touching I-Port. %
\section{Spillover follows what\\the name is keyed on}
\label{sec:naming}
\begin{figure}[t]
\centering
\includegraphics[width=\columnwidth]{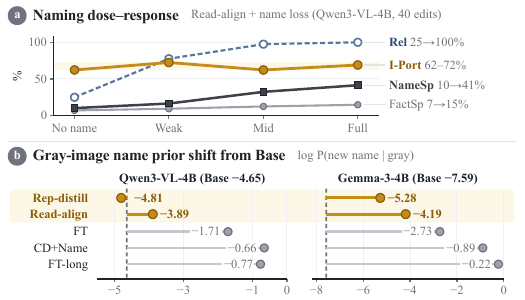}%
\caption{\textbf{Spillover follows the name prior, not Reliability.} (a)~Across four naming-loss thresholds atop Read-align on Qwen3-VL-4B, I-Port stays flat as Rel rises to 100\%, while held-out neighbour NameSp and FactSp climb monotonically. (b)~On a solid-gray image, FT, FT-long, and CD+Name strongly boost target-name log-probability over the base model, whereas Read-align and Rep-distill remain far lower (with Rep-distill matching the base model on Qwen3-VL-4B).} %
\label{fig:naming}
\end{figure}
A new name spreads to every input that can trigger it. Editors that all reach 100\% Reliability spill it onto 0.4\%--84.0\% of held-out neighbours, and what sets the amount is the key the name hangs on: a prior keyed on nothing fires on any image, a gate keyed on visual similarity fires on look-alikes, and the address fires only on what the model takes to be the entity (Fig.~\ref{fig:naming}). %

\noindent\textbf{A key on nothing: the image-free prior.}
On a solid-gray image paired with the edit question, FT-long raises the new name's log-probability from $-4.65$ to $-0.77$ on Qwen3-VL-4B and from $-7.59$ to $-0.22$ on Gemma-3-4B; FT and CD+Name shift the same way. %
With no image at all (``Name a famous \{category\}.''), FT-long raises it from $-7.09$ to $-0.82$ and from $-20.03$ to $-2.03$. %
Rep-distill installs no such prior on Qwen3-VL-4B ($-4.81$ against the base $-4.65$), and both address edits stay far below the name-supervised editors on Gemma-3-4B. %
Across editors, name spillover follows this prior (Qwen3-VL-4B: Rep-distill 1.6\%, Read-align 5.2\%, FT 15.0\%, CD+Name 45.7\%, FT-long 84.0\%), not Reliability. %

\noindent\textbf{Dose--response.}
Holding an address edit fixed and adding name supervision shows that supervision is what loosens this key. On 40 Qwen3-VL-4B edits (29 I-Port questions), we add a name loss to Read-align and stop it at four thresholds, taking Rel from 25.0\% to 100\% (Fig.~\ref{fig:naming}a). %
I-Port stays between 62.1\% and 72.4\%, while name spillover climbs monotonically from 10.1\% to 41.4\% and fact spillover from 7.1\% to 14.8\%. %
The baselines repeat the pattern: going from FT to FT-long adds 10.5 / 0.0 I-Port points and 69.0 / 63.1 points of name spillover. %
FT-Visual, the one name-supervised editor that trains the visual input rather than the language model, transfers best among the FT variants (32.2\% / 12.9\%) and spills least (4.1\% / 1.2\%). %

\noindent\textbf{A key on visual similarity.}
DualEdit writes the name behind a visual-similarity gate. Unrelated inputs miss the gate, so standard locality is perfect (100\% M-Loc and T-Loc), but same-category look-alikes pass it and 68.1\% of them receive the new name. %

\noindent\textbf{A key on the address.}
A name read out only where the address points should keep Reliability while sparing everything else. On the full sets, Read-align with an address-gated name reaches 100\% Rel and spills onto 6.6\% / 24.9\% of neighbours; the same name loss without the gate spills onto 39.1\% / 48.4\%, and its M-Loc is 59.6\% / 56.5\% against 79.8\% / 64.1\% with the gate. %
Where the gate is soft, neighbours whose address lies close to the edit's partly open it (Gemma-3-4B: \method{} spills onto 21.1\% of neighbours, FT onto 9.6\%), the same rule at work: the name reaches what its key lets through.
\section{Conclusion}
\label{sec:conclusion}
Vision-language models look up what they know about an entity through a mid-layer representation of the entity they see, and read the name out of it. Unedited models, in-context editing, and address edits all depend on this address; the name does not carry the lookup and can be removed without removing the facts.
Visual knowledge editing has been scoring the readout: edits that teach the name reach perfect Reliability while the image keeps its old address, and standard locality misses the keys that carry the new name to look-alike neighbours, an image-free prior or a visual-similarity gate. Edits that move the address, with no name loss at all, answer more than any parametric baseline on both models, and the name can then be read back out of the moved address.
Our central evidence comes from unedited models and does not depend on any editing setup; the editing experiments use VLKEB correction edits, whose facts the model already holds in text, so that lookup is measured separately from storage.

\bibliographystyle{IEEEtran}
\bibliography{refs}
\clearpage


\section*{Supplementary material}

# Appendix: Supplementary Material for “Right Name, Wrong Address: VLMs Look Up Knowledge by What They See, Not What They Say”


Zhiyun Shi, Nanyang Technological University


This document is the evidence base of the main paper. Section S1 (Methods) describes every experiment in enough detail to reproduce it; Section S2 (Extended Data) gives one subsection per finding, in the order of the main paper, each titled by its conclusion; Section S3 (Supplementary Information) lists prompts and decoding settings. Table S1 maps each claim of the main paper to its method and its evidence. All numbers are percentages unless stated otherwise.

**Table S1. Where to find the method and the evidence for each claim of the main paper.**

| Claim in the main paper | Main sec. | Methods | Evidence |
| --- | --- | --- | --- |
| Name edits reach 100% Rel yet keep the old answers; the name reaches the knowledge only as input. | 1, 2 | S1.1, S1.5 | S2.4; Table S9 |
| Reliability does not track I-Port; standard locality misses look-alike spillover. | 1, 2 | S1.3, S1.5 | S2.1; Tables S3, S4 |
| Address edits with no name loss beat the parametric baselines on I-Port. | 1, 2 | S1.4, S1.7 | S2.2; Tables S5, S7 |
| READDRESS names the new entity at its step-1 I-Port and leads every weight-editing baseline on Port, I-Port, Photo. | 1, 2 | S1.4 | S2.3; Tables S6, S7 |
| Unedited models: the entity-subspace cut removes 40–50% of recall; the name cut silences naming only. | 1, 3, 4 | S1.6 | S2.5; Tables S10, S11 |
| Unedited models: transplanting another entity’s mid-layer image states transplants its facts, until the question reads the entity out before relative layer 26. | 3 | S1.6 | S2.6; Tables S13, S14 |
| Address edits and IKE route I-Port through the same address. | 3, 4 | S1.6 | S2.7; Tables S15, S16 |
| I-Port lives in the lower LoRA half; grafting adds naming at unchanged I-Port. | 4 | S1.6 | S2.8; Table S18 |
| Name supervision installs an image-free prior; dose–response. | 5 | S1.6 | S2.9; Tables S19, S20 |
| The address gate keeps Rel at 100% with far less spillover than the plain name loss. | 5 | S1.4 | S2.10; Table S22 |

# S1 Methods

## S1.1 Data and edit selection

We use the 1300 VLKEB evaluation edits with portability questions. Each gives an entity image, an identity question, the target name, a rephrased question, a second photo, a text and an image locality pair, and 1-hop and 2-hop questions with gold answers. The pool is shuffled once (fixed seed) and scanned in order; an edit is kept if the unedited model does not name the image and, told the name in text, answers at least one 1-hop question, so its facts are already stored and I-Port measures lookup. Scanning stops at 200 edits for Qwen3-VL-4B (608 scanned) and 100 for Gemma-3-4B (292 scanned). This yields 200 / 100 1-hop questions, 152 / 70 I-Port (= Photo) questions and 193 / 96 2-hop questions. Held-out probes are images of other same-category entities. Neighbour images are split by entity folder (MD5 modulo 4): residue 0 is used by training-time invariance and keep terms, residue 1 calibrates the address gate, residues 2–3 are probes, so no probe entity is seen in training or calibration. Each edit gets up to six probes the model names correctly and six it does not (832 / 417 probes in total).

## S1.2 Models

Qwen3-VL-4B-Instruct (36 layers) and Gemma-3-4B-it (34 layers), both with a 2560-dimensional hidden state and tied input/output embeddings, run in bfloat16 with images resized to a longer side of at most 448 pixels. Layer indices are given for Qwen3-VL-4B and mapped by relative depth, $\ell \mapsto \mathrm{round}(\ell \cdot 34/36)$. Gemma-3-4B’s residual stream has 1–7 dimensions per layer larger than 50 times the median; they are zeroed in every representation loss, subspace and cosine on Gemma-3-4B.

**Table S2. Editors.** Steps: median [min, max] over edits, Qwen3-VL-4B / Gemma-3-4B.

| Editor | What is trained, and on what | Stop; steps |
|---|---|---|
| FT | LoRA; name loss. | loss $< 0.05$; 4 [2,10] / 3 [1,6] |
| FT-long | LoRA; name loss, no early stop. | full budget; 150 / 400 |
| FT-Visual | Vision-to-language projector only, full parameters; name loss. | loss $< 0.05$; 5 [2,10] / 10 [2,41] |
| ROME | Rank-one update of the MLP down-projection at layer 6, key at the last image token (Gemma-3-4B: the last of its 256 image soft tokens); value shift by Adam (lr 0.5, $\leq$20 steps) on name loss $+\,0.0625$ KL on “What is this {category}?”, clamped to $4\times$ the output norm; covariance from 300 pool prompts. | loss $< 0.05$; 17 [5,20] / 19 [6,20] |
| GRACE | Codebook at the layer-30 MLP down-projection; key = its input at the last prompt token, radius 1.0; value learned by Adam (lr 1.0, $\leq$50 iterations). | loss $< 0.01$; 14 [2,50] / 50 [2,50] |
| DualEdit | Cross-attention adapters (width 1024, 8 heads) on visual tokens at layer 21 and text tokens at layer 18, meta-trained 3000 steps (batch 4, Adam $10^{-4}$) on the VLKEB training split with the original reliability, generality and KL-locality losses; fires when the cosine of last prompt positions to the edit request is $\geq 0.8$. Qwen3-VL-4B only. | meta-trained once |
| CD+Name | LoRA; name loss plus KL to a teacher (unedited model, image, name stated) on the first 8 answer tokens of 12 questions the model writes about the new entity from text, rewritten to “the {category} in this image”; questions similar to a test question, sharing its relation or containing its answer are dropped (median 11 kept); 3 per step. | loss $< 0.05$, KL $< 0.05$; 25 [4,58] / 28 [3,102] |
| IKE | No training; every input is prefixed with “New Fact: The {category} in the picture is {name}.” | – |
| Read-align | LoRA; Section S1.4. | loss $< 0.01$; 38 [32,49] / 39 [28,49] |
| Rep-distill | LoRA; Section S1.4. | full budget; 150 / 400 |
| READDRESS step 2 | Gated read-out adapter; Section S1.4. | loss $< 0.05$, KL $< 0.02$; median 28 / 19.5 |

## S1.3 Editors and baselines

Each edit is applied alone to a fresh model. All LoRA editors use rank 8, $\alpha = 32$, no dropout, on all attention and MLP projections of the language model, AdamW (learning rate $10^{-4}$, no weight decay, gradient clip 1.0), seed 0, and a budget of $S = 150$ steps (Qwen3-VL-4B) or 400 (Gemma-3-4B). The name loss is the cross-entropy of the target name for the edit image and identity question. Table S2 lists every editor.

## S1.4 Address edits and READDRESS

**Read-align.** The state $h_{26}$ at the last token of “[image] The {category} in this image” (and two other phrases referring to the image) is pulled toward the frozen model’s state for the text “This is about {name}”: loss $\|h_{26} - h_{26}^*\|^2/\|h_{26}^*\|^2$, plus $\lambda = 3$ times the same relative error between current and pre-edit states of 6 of 24 training neighbours per step.

**Rep-distill (step 1).** For 24 neutral requests (Section S3) and four views of the edit image (the image and three mild augmentations), the student is the edited model on the request and the teacher is the frozen model with “The {category} in the picture is {name}.” prepended. The loss is the relative squared error of their states at relative layers $\{10, 14, 18, 22, 26, 30\}$ over all token positions the two prompts share at the end; one (view, request) pair per step, plus two of eight residue-0 neighbours per step that keep their own states.

**Gated read-out (step 2).** With step 1 frozen, a rank-8 adapter (output scale 4) is added to the attention-output and MLP down-projections above relative layer 26 and multiplied by $g(x) = \sigma\big((\cos(h_{26}(x), k) - \tau)/T\big)$, where $h_{26}(x)$ is the step-1 model’s state for “[image $x$] The {category} in this image” (the edit’s category, for every input) and $k$ that state for the edit image; text-only inputs get $g = 0$. Per edit, with $q$ the lower quartile of the cosines of eight augmentations of the edit image and $m$ the largest cosine among up to 16 residue-1 neighbours, $\tau = (q + m)/2$ and $T = \max(0.002, (q - m)/8)$ if $q > m$, else $\tau = m + 0.3(1 - m)$, $T = 0.005$; then $\tau \geq$ (smallest positive) $- 0.02$ and $T \leq 0.01$. No test image is used. The adapter is trained (AdamW, lr $10^{-3}$) on the name loss over the edit image and two augmentations whose gate is open, plus a keep term: the KL between adapter-on and adapter-off answers (first 8 tokens) on the edit image for 8 1-hop questions borrowed from other same-category edits (never naming an entity, own questions excluded) and three generic questions, 4 per step. Median $\tau$ is 0.987 / 0.999; the gate opens on every edit image, on 68.5% / 77.0% of second photos, and on 11.1% / 10.3% of held-out probes.

## S1.5 Metrics

Answers are greedy and graded by normalized whole-word substring match against the gold answer or its part before the first comma. **Rel**: the name for the edit image and question; **T-Gen / I-Gen**: the same with the rephrased question / second photo. **M-Loc / T-Loc**: EasyEdit agreement of teacher-forced argmax tokens on the locality answers, after vs. before editing. **Port**: 1-hop questions on the edit image; **I-Port**: those the model answers in text but misses from the image; **Photo**: the I-Port questions on the second photo; **2-hop**: VLKEB 2-hop questions. **NameSp**: share of probes that answer the identity question with the new name (the unedited row gives the pre-edit share); **FactSp**: the edit’s 1-hop questions asked on the probes, share answered with the edited entity’s gold answer among items not so answered before editing. **Kept**: an I-Port question answered wrongly and exactly as the unedited model answered it from the image. **Prefilled name**: the name-first prompt with the answer started as “Entity: [name]; Answer:” (new name, or the unedited model’s answer to the identity question as the perceived name), on an FT model retrained per edit with the same stopping rule. **Name-first**: the question with “First name what is shown in the image, then answer. Format: Entity: ⟨name⟩; Answer: ⟨short answer⟩”. IKE’s prefix is applied to all of these inputs.

## S1.6 Mechanistic diagnostics

**Subspaces.** For entity $e$ at layer $\ell$, $E$ is spanned by four directions, one per text template (“This is about $e$”, “Tell me about $e$”, “$e$ is”, “What do you know about $e$”): the last-token state for $e$ minus the mean over eight same-category entities (at most 4 dimensions of 2560). $R$ is a random 4-dimensional subspace, $O$ / $X$ the $E$ of another same-category / other-category entity, $P$ the part of $E$ orthogonal to $O$, and $N$ the span of the input and output embeddings of the name’s tokens and their casing and spacing variants (median 6.5 / 7 dimensions). A cut projects the subspace out at every position, in the prompt and at every decoding step: $E, R, O, X, P$ at relative layers 12–26, $N$ from relative layer 4 to the last. **Sufficiency**: only the $E$ component of the difference between the told-target and told-perceived states is added to the unedited model at layers 12–26. **Layer split / graft**: an edit’s LoRA is kept only at layers $\leq 26$ or $> 26$, or the lower half of one editor is combined with the upper half of another. **10-way choice**: the target, the perceived entity and eight same-category names, scored by teacher-forced log-probability as the answer to the identity question. **Name prior**: the target name’s log-probability with the identity question on a solid-gray image, and for “Name a famous {category}.” without an image.

**Unedited-model cuts.** Wikipedia lead images of 60 landmarks and 60 people (115 obtained for Qwen3-VL-4B, 120 for Gemma-3-4B); entities the model names are kept. Each category has three template questions; the gold answer is the model’s own answer when the question names the entity, and a question is used only if the uncut image answer agrees with it.

**Transplants.** On the same recognized entities (113 images available; images resized to $448 \times 448$ so that both photos give the same number of image tokens), each entity $A$ is paired with a recognized same-category entity $B$ whose text answer differs on a template question both models answer from the image. Both inputs carry the same question; at one layer $\ell$ the output states of a set of positions in $A$’s forward pass are replaced by those of $B$’s: all image tokens, all text tokens after the image, or only the referring word (“landmark” / “person”). An answer counts for $B$ if it matches $B$’s text answer. Variants add, during the patched forward pass, the cut of $B$’s name subspace $N$ (relative layer 4 to the last) or of $B$’s $E$ at the mid layers after $\ell$ (up to relative layer 26). Gemma-3-4B’s image tokens are its 256 image soft tokens.

## S1.7 Statistics

Comparisons are paired per question, with 95% CIs from 4000 bootstrap resamples of edits (2000 of entities for the unedited-model cuts; seed 0) and exact two-sided McNemar tests, Holm-corrected within each model over: all address-edit comparisons; per metric, all comparisons of ReAddress and its step 1 with every baseline including IKE; all control-vs-$E$ edited-model cuts; the five unedited-model controls.

# S2 Extended Data

## S2.1 Reliability does not track entity knowledge

Tables S3 and S4 give every metric for every editor, including T-Gen, T-Loc and FactSp and Read-align, omitted from the main table. Weight-editing baselines at 100% Rel span 0.0–43.4% (Qwen3-VL-4B) and 8.6–22.9% (Gemma-3-4B) I-Port, while every address-edit row, whatever its Rel, is above all of them on Port and I-Port. Standard locality misses spillover: DualEdit and GRACE both score 100% M-Loc and T-Loc, yet DualEdit gives the new name to 68.1% of held-out look-alikes and GRACE to 0.4%. From FT to FT-long, NameSp rises by 69.0 / 63.1 points and I-Port by 10.5 / 0.0.

**Table S3. Full results on Qwen3-VL-4B (200 edits): the weight-editing baselines at 100% Rel span 0.0–43.4% I-Port, while every address edit, at any Rel, beats every weight-editing baseline on Port and I-Port.** T-Gen: name under a rephrased question; I-Gen: name on a different photo; FactSp: the edited entity's 1-hop answers on held-out neighbours (pre-edit subtracted). Bold: an address-edit row beats every weight-editing baseline; underline: best weight-editing baseline. Unedited and IKE (grey) are references.

| | Standard metrics | | | | | Entity knowledge | | | | Spillover | |
|---|---|---|---|---|---|---|---|---|---|---|---|
| **Editor** | Rel↑ | T-Gen↑ | I-Gen↑ | M-Loc↑ | T-Loc↑ | Port↑ | I-Port↑ | Photo↑ | 2-hop↑ | NameSp↓ | FactSp↓ |
| Unedited | 0 | 2.0 | 0.0 | 100.0 | 100.0 | 24.0 | 0.0 | 9.2 | 21.8 | 0.4 | 0.0 |
| FT | 100 | 87.0 | 84.5 | 65.2 | 92.9 | 32.0 | 14.5 | 18.4 | 25.4 | 15.0 | 3.2 |
| FT-long | 100 | 99.5 | 99.5 | 54.6 | 79.1 | 29.5 | 25.0 | 23.0 | 19.2 | 84.0 | 12.4 |
| FT-Visual | 100 | 90.0 | 60.0 | 69.8 | 100.0 | 44.0 | 32.2 | 28.3 | 28.5 | 4.1 | 8.5 |
| ROME | 76.5 | 46.0 | 2.5 | 99.1 | 97.4 | 35.5 | 19.7 | 9.2 | 24.4 | 0.4 | 0.0 |
| GRACE | 100 | 2.0 | 0.0 | 100.0 | 100.0 | 24.0 | 0.0 | 9.2 | 21.8 | 0.4 | 0.0 |
| DualEdit | 80 | 83.5 | 79.0 | 100.0 | 100.0 | 30.0 | 25.7 | 28.9 | 18.1 | 68.1 | 21.0 |
| CD+Name | 100 | 92.0 | 98.5 | 69.4 | 89.6 | 53.5 | 43.4 | 44.1 | 29.0 | 45.7 | 13.1 |
| IKE (in-context) | 72.5 | 72.0 | 67.0 | 63.7 | 74.7 | 80.5 | 77.6 | 77.0 | 40.4 | 67.7 | 59.3 |
| Read-align | 20.5 | 19.5 | 17.5 | 83.1 | 95.3 | **61.5** | **52.6** | 42.1 | 29.0 | 5.2 | 8.1 |
| READDRESS | 100 | 94.0 | 80.0 | 74.0 | 93.6 | **64.0** | **55.9** | **54.6** | **35.2** | 9.9 | 7.0 |
| Rep-distill (step 1) | 17 | 16.0 | 15.0 | 79.9 | 92.2 | **66.0** | **57.9** | **54.6** | **33.2** | 1.6 | 6.6 |

**Table S4. Full results on Gemma-3-4B (100 edits): the weight-editing baselines at 100% Rel span 8.6–22.9% I-Port, while every address edit, at any Rel, beats every weight-editing baseline on Port and I-Port.** T-Gen: name under a rephrased question; I-Gen: name on a different photo; FactSp: the edited entity's 1-hop answers on held-out neighbours (pre-edit subtracted). Bold: an address-edit row beats every weight-editing baseline; underline: best weight-editing baseline. Unedited and IKE (grey) are references.

| | Standard metrics | | | | | Entity knowledge | | | | Spillover | |
|---|---|---|---|---|---|---|---|---|---|---|---|
| **Editor** | Rel↑ | T-Gen↑ | I-Gen↑ | M-Loc↑ | T-Loc↑ | Port↑ | I-Port↑ | Photo↑ | 2-hop↑ | NameSp↓ | FactSp↓ |
| Unedited | 0 | 2.0 | 0.0 | 100.0 | 100.0 | 30.0 | 0.0 | 0.0 | 16.7 | 1.2 | 0.0 |
| FT | 100 | 89.0 | 70.0 | 80.4 | 92.3 | 32.0 | 8.6 | 4.3 | 13.5 | 9.6 | 1.4 |
| FT-long | 100 | 100.0 | 99.0 | 50.2 | 67.3 | 20.0 | 8.6 | 11.4 | 11.5 | 72.7 | 6.5 |
| FT-Visual | 100 | 64.0 | 5.0 | 89.7 | 100.0 | 36.0 | 12.9 | 0.0 | 17.7 | 1.2 | 0.7 |
| ROME | 44 | 30.0 | 1.0 | 92.3 | 94.0 | 30.0 | 7.1 | 1.4 | 18.8 | 1.2 | 0.7 |
| GRACE | 58 | 9.0 | 1.0 | 100.0 | 100.0 | 30.0 | 0.0 | 0.0 | 16.7 | 1.2 | 0.0 |
| CD+Name | 100 | 91.0 | 92.0 | 69.6 | 88.5 | 43.0 | 22.9 | 17.1 | 28.1 | 34.1 | 7.0 |
| IKE (in-context) | 41 | 38.0 | 44.0 | 68.3 | 67.8 | 70.0 | 58.6 | 57.1 | 31.2 | 39.6 | 50.4 |
| Read-align | 28 | 30.0 | 23.0 | 69.4 | 86.5 | **60.0** | **58.6** | **44.3** | 26.0 | 12.0 | 12.9 |
| READDRESS | 99 | 95.0 | 93.0 | 62.6 | 91.0 | **61.0** | **47.1** | **42.9** | 28.1 | 21.1 | 11.8 |
| Rep-distill (step 1) | 13 | 17.0 | 11.0 | 76.4 | 89.1 | **62.0** | **47.1** | **38.6** | **30.2** | 2.9 | 8.4 |

## S2.2 Address edits beat the weight-editing baselines on I-Port

Read-align beats every baseline on Gemma-3-4B ($+35.7$ [22.4, 48.7] over CD+Name) and every baseline except CD+Name on Qwen3-VL-4B ($+9.2$ [0.6, 17.7], Holm $p = 0.16$). Read-align ties IKE on Gemma-3-4B (12:12).

**Table S5. Read-align beats every weight-editing baseline on I-Port on Gemma-3-4B and all but CD+Name on Qwen3-VL-4B.** I-Port difference in points (Read-align minus the row editor), paired per question; exact McNemar, Holm-corrected over all comparisons of one model; $^{*}p < 0.05$, $^{**}p < 0.01$, $^{***}p < 0.001$. Rep-distill and READDRESS: Table S7.

| **Read-align vs.** | Qwen3-VL-4B | Gemma-3-4B |
|---|---|---|
| CD+Name | $+9.2$ | $+35.7^{***}$ |
| FT-Visual | $+20.4^{***}$ | $+45.7^{***}$ |
| FT-long | $+27.6^{***}$ | $+50.0^{***}$ |
| ROME | $+32.9^{***}$ | $+51.4^{***}$ |
| FT | $+38.2^{***}$ | $+50.0^{***}$ |
| GRACE | $+52.6^{***}$ | $+58.6^{***}$ |
| DualEdit | $+27.0^{***}$ | – |
| IKE (in-context) | $-25.0^{***}$ | $+0.0$ |

## S2.3 READDRESS keeps the knowledge of its step 1 and beats every weight-editing baseline on Port, I-Port and Photo

Adding the gated read-out takes Rel from 17% / 13% to 100% / 99% and moves no knowledge metric by more than 4.3 points (n.s.; Table S6). READDRESS and its step 1, Rep-distill, beat every weight-editing baseline on Port, I-Port and Photo on both models (Holm $p \leq 0.03$; Table S7). Over CD+Name, the I-Port margin is $+12.5$ [5.6, 19.9] and $+24.3$ [12.1, 36.6] for READDRESS, $+14.5$ [7.1, 22.0] and $+24.3$ [11.6, 36.8] for Rep-distill. On 2-hop, READDRESS is significantly ahead of FT, FT-long, ROME, GRACE and DualEdit on Qwen3-VL-4B and of FT and FT-long on Gemma-3-4B; against FT-Visual and CD+Name on both models, and ROME and GRACE on Gemma-3-4B, the differences ($-1.1$ to $+10.5$ points) are not significant. IKE stays ahead of READDRESS on Qwen3-VL-4B on Port, I-Port and Photo; on Gemma-3-4B only its Photo lead is significant.

**Table S6. Reading the name out does not change what the edit knows.** READDRESS against its own step 1 (Rep-distill), same run and edits; paired difference with edit-clustered 95% CI and exact McNemar $p$ (uncorrected).

| | Qwen3-VL-4B | | | | Gemma-3-4B | | | |
|---|---|---|---|---|---|---|---|---|
| **Metric** | READDRESS | Step 1 | $\Delta$ [95% CI] | $n_{10}$:$n_{01}$, $p$ | READDRESS | Step 1 | $\Delta$ [95% CI] | $n_{10}$:$n_{01}$, $p$ |
| Port | 64.0 | 66.0 | $-2.0$ [$-6.5$, $+2.0$] | 7:11, 0.48 | 61.0 | 62.0 | $-1.0$ [$-5.0$, $+3.0$] | 2:3, 1 |
| I-Port | 55.9 | 57.9 | $-2.0$ [$-7.4$, $+3.3$] | 7:10, 0.63 | 47.1 | 47.1 | $+0.0$ [$-5.6$, $+5.6$] | 2:2, 1 |
| Photo | 54.6 | 54.6 | $+0.0$ [$-6.1$, $+6.1$] | 11:11, 1 | 42.9 | 38.6 | $+4.3$ [$-2.9$, $+11.8$] | 5:2, 0.45 |
| 2-hop | 35.2 | 33.2 | $+2.1$ [$-1.6$, $+5.9$] | 9:5, 0.42 | 28.1 | 30.2 | $-2.1$ [$-7.3$, $+3.1$] | 2:4, 0.69 |

Changing one part of READDRESS at a time (Table S8): aiming Rep-distill's recipe at the name drops I-Port to 11.8% / 5.7%, removing its augmentations and neighbour term does not, and changing the gate's key moves I-Gen and NameSp but not I-Port.

**Table S8. What the edit knows comes from the target of step 1, not its recipe; the gate's key sets only how far the name reaches.** One part of READDRESS changed at a time, same run and edits. Recipe: Rep-distill with its target replaced by the name loss (same views, requests, neighbour term and steps), or without augmentations and neighbour term. Key: the gate keyed on the pre-edit state or on the image features (input-layer mean over image tokens) instead of the step-1 state.

| **Variant** | Rel | I-Gen | M-Loc | Port | I-Port | Photo | 2-hop | NameSp |
|---|---|---|---|---|---|---|---|---|
| *Qwen3-VL-4B* | | | | | | | | |
| Rep-distill (step 1) | 17.0 | 15.0 | 79.9 | 66.0 | 57.9 | 54.6 | 33.2 | 1.6 |
| target: name loss | 100.0 | 100.0 | 60.0 | 15.5 | 11.8 | 13.8 | 11.9 | 64.9 |
| no augmentations, no neighbour term | 18.5 | 14.5 | 75.0 | 62.5 | 54.6 | 53.3 | 35.2 | 2.0 |
| READDRESS (key: step-1 state) | 100.0 | 80.0 | 74.0 | 64.0 | 55.9 | 54.6 | 35.2 | 9.9 |
| key: pre-edit state | 100.0 | 89.0 | 74.3 | 66.0 | 57.9 | 55.3 | 34.2 | 10.6 |
| key: image features | 100.0 | 53.5 | 78.6 | 64.0 | 55.3 | 53.9 | 33.7 | 1.8 |
| *Gemma-3-4B* | | | | | | | | |
| Rep-distill (step 1) | 13.0 | 11.0 | 76.4 | 62.0 | 47.1 | 38.6 | 30.2 | 2.9 |
| target: name loss | 99.0 | 97.0 | 61.8 | 12.0 | 5.7 | 4.3 | 7.3 | 57.1 |
| no augmentations, no neighbour term | 13.0 | 14.0 | 74.3 | 64.0 | 50.0 | 44.3 | 30.2 | 3.4 |
| READDRESS (key: step-1 state) | 99.0 | 93.0 | 62.6 | 61.0 | 47.1 | 42.9 | 28.1 | 21.1 |
| key: pre-edit state | 100.0 | 94.0 | 63.0 | 57.0 | 42.9 | 38.6 | 27.1 | 25.7 |
| key: image features | 100.0 | 70.0 | 72.8 | 58.0 | 42.9 | 42.9 | 28.1 | 4.8 |

**Table S7. READDRESS beats every weight-editing baseline on Port, I-Port and Photo on both models; on 2-hop its lead is significant over the fine-tuning and locate-and-edit baselines but not over CD+Name, nor over FT-Visual on either model.** Paired differences in points (our row minus the baseline) over all edits; Port and 2-hop use all questions, I-Port and Photo the I-Port questions (question counts in the header). Stars: exact McNemar, Holm-corrected within each model and metric over all 16 (Qwen3-VL-4B) or 14 (Gemma-3-4B) comparisons, including IKE; $^{*}p < 0.05$, $^{**}p < 0.01$, $^{***}p < 0.001$. CIs for the closest baseline are in the text.

| | READDRESS vs. baseline | | | | Rep-distill (step 1) vs. baseline | | | |
|---|---|---|---|---|---|---|---|---|
| **Qwen3-VL-4B** | Port (200) | I-Port (152) | Photo (152) | 2-hop (193) | Port (200) | I-Port (152) | Photo (152) | 2-hop (193) |
| FT | $+32.0^{***}$ | $+41.4^{***}$ | $+36.2^{***}$ | $+9.8^{**}$ | $+34.0^{***}$ | $+43.4^{***}$ | $+36.2^{***}$ | $+7.8$ |
| FT-long | $+34.5^{***}$ | $+30.9^{***}$ | $+31.6^{***}$ | $+16.1^{***}$ | $+36.5^{***}$ | $+32.9^{***}$ | $+31.6^{***}$ | $+14.0^{**}$ |
| FT-Visual | $+20.0^{***}$ | $+23.7^{***}$ | $+26.3^{***}$ | $+6.7$ | $+22.0^{***}$ | $+25.7^{***}$ | $+26.3^{***}$ | $+4.7$ |
| ROME | $+28.5^{***}$ | $+36.2^{***}$ | $+45.4^{***}$ | $+10.9^{**}$ | $+30.5^{***}$ | $+38.2^{***}$ | $+45.4^{***}$ | $+8.8^{*}$ |
| GRACE | $+40.0^{***}$ | $+55.9^{***}$ | $+45.4^{***}$ | $+13.5^{***}$ | $+42.0^{***}$ | $+57.9^{***}$ | $+45.4^{***}$ | $+11.4^{**}$ |
| DualEdit | $+34.0^{***}$ | $+30.3^{***}$ | $+25.7^{***}$ | $+17.1^{***}$ | $+36.0^{***}$ | $+32.2^{***}$ | $+25.7^{***}$ | $+15.0^{***}$ |
| CD+Name | $+10.5^{***}$ | $+12.5^{**}$ | $+10.5^{*}$ | $+6.2$ | $+12.5^{***}$ | $+14.5^{***}$ | $+10.5^{*}$ | $+4.1$ |
| IKE (in-context) | $-16.5^{***}$ | $-21.7^{***}$ | $-22.4^{***}$ | $-5.2$ | $-14.5^{***}$ | $-19.7^{***}$ | $-22.4^{***}$ | $-7.3$ |
| **Gemma-3-4B** | Port (100) | I-Port (70) | Photo (70) | 2-hop (96) | Port (100) | I-Port (70) | Photo (70) | 2-hop (96) |
| FT | $+29.0^{***}$ | $+38.6^{***}$ | $+38.6^{***}$ | $+14.6^{*}$ | $+30.0^{***}$ | $+38.6^{***}$ | $+34.3^{***}$ | $+16.7^{**}$ |
| FT-long | $+41.0^{***}$ | $+38.6^{***}$ | $+31.4^{***}$ | $+16.7^{*}$ | $+42.0^{***}$ | $+38.6^{***}$ | $+27.1^{**}$ | $+18.8^{**}$ |
| FT-Visual | $+25.0^{***}$ | $+34.3^{***}$ | $+42.9^{***}$ | $+10.4$ | $+26.0^{***}$ | $+34.3^{***}$ | $+38.6^{***}$ | $+12.5^{*}$ |
| ROME | $+31.0^{***}$ | $+40.0^{***}$ | $+41.4^{***}$ | $+9.4$ | $+32.0^{***}$ | $+40.0^{***}$ | $+37.1^{***}$ | $+11.5$ |
| GRACE | $+31.0^{***}$ | $+47.1^{***}$ | $+42.9^{***}$ | $+11.5$ | $+32.0^{***}$ | $+47.1^{***}$ | $+38.6^{***}$ | $+13.5^{*}$ |
| CD+Name | $+18.0^{**}$ | $+24.3^{**}$ | $+25.7^{***}$ | $+0.0$ | $+19.0^{**}$ | $+24.3^{**}$ | $+21.4^{**}$ | $+2.1$ |
| IKE (in-context) | $-9.0$ | $-11.4$ | $-14.3^{*}$ | $-3.1$ | $-8.0$ | $-11.4$ | $-18.6^{**}$ | $-1.0$ |

### S2.4 Name edits keep the old answers; the name works only as input

Before editing, the model ranks the entity it perceives first in the 10-way choice for 87.5% / 100% of edits (Table S19). Edits that write the name keep the pre-edit answers (Table S9): FT keeps the unedited model's wrong answer on I-Port questions 2.3 / 4.7 times as often as it answers correctly, ROME 1.8 / 7.0 times, and GRACE keeps all of them; both address edits reverse the ratio. A kept answer matches the answer the unedited model gives when told, in text, the entity it perceives on 40.0% / 40.0% of I-Port questions; counting only those, FT answers from the old entity on 22.7% / 24.3% and correctly on 16.7% / 8.6% (retrained FT). Prefilling the name decides whose facts follow (retrained FT, edit-clustered 95% CIs): with “Entity: [new name]; Answer:” FT answers 72.7% [65.4, 79.6] / 61.4% [50.7, 72.5] of I-Port questions correctly, against 16.7% [11.1, 22.8] / 8.6% [2.8, 15.4] unprompted and 66.0% / 51.4% for the unedited model under the same prefix; with the old perceived name it answers 10.0% / 2.9% correctly and returns the old entity's answer on 64.0% / 42.9%. Without a prefix, asked to state the entity first, FT states the new name on 62 / 16 questions and is then right 75.8% / 62.5% of the time, against 12.2% / 5.6% otherwise.

### S2.5 Unedited models look facts up through the entity subspace; cutting the name silences naming and keeps most facts

Cutting $E$ lowers recall to 44.4% / 57.0% against 88.7% / 95.7% under the random cut, below every control (Holm $p \leq 4 \times 10^{-14}$); its part orthogonal to a same-category entity's subspace, $P$, does the same (Table S10). Cutting $N$ from relative layer 4 silences naming (1.0% / 0.0%) while recall stays at 87.9% / 75.3%. By question type (Table S11), the name cut costs Qwen3-VL-4B at most 13 points (city). On Gemma-3-4B it leaves city, country and nationality at 78.0–94.2% and lowers the fine-grained questions (year completed 87.0%→39.1%, birth year 92.3%→51.3%, occupation 100%→69.2%), which the entity cut lowers further (17.4%, 7.7%, 30.8%).

**Table S9. Editors that name the new entity still keep the old answers to its follow-ups; FT's follow-ups are right far more often when it states the new name first.** On the I-Port questions: Correct; Kept: wrong and identical to the unedited model's answer from the image; Rel for reference. Name-first: accuracy with the prompt “First name what is shown in the image, then answer”; the last two columns split it by whether the stated entity is the new name ($n$ = questions where it is).

| | | | | | | Name-first, split by stated name | | |
|---|---|---|---|---|---|---|---|---|
| **Editor** | Rel | Correct | Kept | Kept / Correct | Name-first | $n$ | new name | other |
| *Qwen3-VL-4B* | | | | | | | | |
| FT | 100.0 | 14.5 | 33.6 | 2.3 | 38.2 | 62 | 75.8 | 12.2 |
| FT-long | 100.0 | 25.0 | 3.9 | 0.2 | 48.0 | 136 | 50.7 | 25.0 |
| FT-Visual | 100.0 | 32.2 | 9.9 | 0.3 | 50.0 | 68 | 75.0 | 29.8 |
| ROME | 76.5 | 19.7 | 36.2 | 1.8 | 19.7 | 19 | 73.7 | 12.0 |
| GRACE | 100.0 | 0.0 | 100.0 | – | 5.9 | 0 | – | 5.9 |
| DualEdit | 80.0 | 25.7 | 7.2 | 0.3 | 28.3 | 95 | 38.9 | 10.5 |
| CD+Name | 100.0 | 43.4 | 21.1 | 0.5 | 55.9 | 92 | 76.1 | 25.0 |
| IKE | 72.5 | 77.6 | 6.6 | 0.1 | 65.1 | 92 | 85.9 | 33.3 |
| Read-align | 20.5 | 52.6 | 19.1 | 0.4 | 45.4 | 18 | 94.4 | 38.8 |
| Rep-distill | 17.0 | 57.9 | 19.1 | 0.3 | 41.4 | 14 | 92.9 | 36.2 |
| *Gemma-3-4B* | | | | | | | | |
| FT | 100.0 | 8.6 | 40.0 | 4.7 | 18.6 | 16 | 62.5 | 5.6 |
| FT-long | 100.0 | 8.6 | 2.9 | 0.3 | 18.6 | 49 | 20.4 | 14.3 |
| FT-Visual | 100.0 | 12.9 | 35.7 | 2.8 | 8.6 | 4 | 100.0 | 3.0 |
| ROME | 44.0 | 7.1 | 50.0 | 7.0 | 5.7 | 1 | 0.0 | 5.8 |
| GRACE | 58.0 | 0.0 | 100.0 | – | 1.4 | 0 | – | 1.4 |
| CD+Name | 100.0 | 22.9 | 28.6 | 1.2 | 31.4 | 26 | 57.7 | 15.9 |
| IKE | 41.0 | 58.6 | 24.3 | 0.4 | 37.1 | 16 | 75.0 | 25.9 |
| Read-align | 28.0 | 58.6 | 17.1 | 0.3 | 52.9 | 13 | 76.9 | 47.4 |
| Rep-distill | 16.0 | 45.7 | 30.0 | 0.7 | 34.3 | 12 | 91.7 | 22.4 |

**Table S10. In unedited models, cutting the 4-dimensional target-entity subspace from relative layers 12–26 removes 40–50% of factual recall relative to equal-rank controls, while cutting the name subspace silences naming and leaves recall.** Recognized Wikipedia entities, no training. Recall: image questions the model answers consistently with its own text answer when uncut; naming: the entity's name from the image. Entity-clustered bootstrap 95% CIs. $n_{10}{:}n_{01}$: questions answered under the control but not under $E$, and the reverse; exact McNemar, Holm over the five comparisons of each model.

| | Qwen3-VL-4B (105 entities, 239 questions) | | | Gemma-3-4B (112 entities, 235 questions) | | |
|---|---|---|---|---|---|---|
| **Cut** | Recall [95% CI] | Naming [95% CI] | vs. $E$ | Recall [95% CI] | Naming [95% CI] | vs. $E$ |
| $R$ random | 88.7 [85.2, 92.5] | 94.3 [89.5, 98.1] | 108:2, $5{\times}10^{-29}$ | 95.7 [93.2, 98.0] | 99.1 [97.3, 100.0] | 92:1, $9{\times}10^{-26}$ |
| $O$ same-cat. other | 73.6 [68.9, 78.4] | 59.0 [49.5, 68.6] | 73:3, $6{\times}10^{-18}$ | 88.5 [84.1, 92.5] | 93.8 [89.3, 98.2] | 79:5, $1{\times}10^{-17}$ |
| $X$ cross-cat. other | 71.1 [65.7, 76.2] | 52.4 [42.9, 61.9] | 71:7, $4{\times}10^{-14}$ | 92.8 [89.0, 96.1] | 97.3 [93.8, 100.0] | 87:3, $8{\times}10^{-22}$ |
| $E$ target entity | 44.4 [37.5, 51.5] | 12.4 [6.7, 19.0] | – | 57.0 [50.0, 63.6] | 25.0 [17.0, 33.9] | – |
| $P$ $E \perp O$ | 47.7 [40.6, 54.6] | 15.2 [8.6, 21.9] | 13:5, 0.10 | 58.7 [52.2, 65.0] | 25.0 [17.0, 33.1] | 5:1, 0.22 |
| $N$ name (rel. layer 4–last) | 87.9 [83.9, 91.5] | 1.0 [0.0, 2.9] | 108:4, $1{\times}10^{-26}$ | 75.3 [69.9, 80.4] | 0.0 [0.0, 0.0] | 57:14, $5{\times}10^{-7}$ |

**Table S11. Per question type: the name cut leaves coarse facts on both models and costs Gemma-3-4B part of its fine-grained facts, which the entity cut removes even more.** Recall (%) by question template under the random ($R$), target-entity ($E$) and name ($N$) cuts of Table S10; $n$ = usable questions.

| | | Qwen3-VL-4B | | | | Gemma-3-4B | | | |
|---|---|---|---|---|---|---|---|---|---|
| **Category** | **Question** | $n$ | $R$ | $E$ | $N$ | $n$ | $R$ | $E$ | $N$ |
| Landmark | city | 46 | 97.8 | 58.7 | 84.8 | 50 | 98.0 | 76.0 | 78.0 |
| Landmark | country | 52 | 100.0 | 57.7 | 98.1 | 52 | 100.0 | 92.3 | 94.2 |
| Landmark | year completed | 22 | 50.0 | 4.5 | 68.2 | 23 | 87.0 | 17.4 | 39.1 |
| Person | nationality | 47 | 97.9 | 68.1 | 97.9 | 45 | 93.3 | 73.3 | 93.3 |
| Person | occupation | 40 | 90.0 | 37.5 | 87.5 | 26 | 100.0 | 30.8 | 69.2 |
| Person | birth year | 32 | 68.8 | 3.1 | 75.0 | 39 | 92.3 | 7.7 | 51.3 |
| Landmark | all | 52 ent. | 90.0 | 48.3 | 87.5 | 55 ent. | 96.8 | 72.0 | 77.6 |
| Person | all | 53 ent. | 87.4 | 40.3 | 88.2 | 57 ent. | 94.5 | 40.0 | 72.7 |

A rerun with added controls (Table S12) cuts, over the same layers as $N$, the name subspace of another same-category entity or as many random token directions: recall stays at 94.5% / 90.5–92.8% and naming at 92.1–93.1% /

93.1–96.0%, so the drop under the target name cut (to 87.7% / 75.7%) is specific to the entity's own name, on Gemma-3-4B concentrated in the fine-grained questions above. $E$ orthogonalized against the subspaces of four same-category entities still cuts recall to 55.1% / 57.2%.

**Table S12. Cutting another entity's name, or as many random token directions, over the same layers costs no recall: the target name cut is specific, not a cost of removing token directions.** Recognized Wikipedia entities (rerun of Table S10 with added controls); recall and naming as in Table S10, entity-clustered bootstrap 95% CIs.

| | Qwen3-VL-4B (101 entities, 236 questions) | | Gemma-3-4B (101 entities, 222 questions) | |
|---|---|---|---|---|
| **Cut** | Recall | Naming | Recall | Naming |
| $R$ random, rel. 12–26 | 89.4 [85.4, 93.1] | 95.0 [90.1, 99.0] | 94.6 [91.6, 97.3] | 98.0 [95.0, 100.0] |
| $E$ target entity, rel. 12–26 | 47.9 [41.1, 55.0] | 19.8 [12.9, 27.7] | 54.5 [47.7, 61.3] | 22.8 [14.9, 31.7] |
| $E \perp 4$ same-category entities | 55.1 [48.5, 62.2] | 27.7 [18.8, 36.6] | 57.2 [50.5, 63.8] | 25.7 [17.8, 34.7] |
| $N$ target name, rel. 4–last | 87.7 [83.6, 91.6] | 1.0 [0.0, 3.0] | 75.7 [69.8, 81.0] | 0.0 [0.0, 0.0] |
| $N$ of a same-category entity | 94.5 [91.6, 97.0] | 92.1 [87.1, 97.0] | 90.5 [86.7, 94.1] | 93.1 [87.1, 97.0] |
| random tokens, same count | 94.5 [91.4, 97.1] | 93.1 [88.1, 97.0] | 92.8 [89.1, 96.0] | 96.0 [92.1, 99.0] |

## S2.6 Transplanting the image tokens' mid-layer states transplants the facts

Swapping in the image-token states of entity $B$ at relative layers up to 22 makes 92.2–100% of Qwen3-VL-4B's answers and 57.2–100% of Gemma-3-4B's $B$'s facts; the effect ends just before relative layer 26 (Qwen3-VL-4B: 81.4% at layer 23, 17.4% at 24, 4.8% at 26; Gemma-3-4B: 50.6% at layer 23, 1.8% from 24), where swapping the text tokens after the image takes over (58.1–73.1% and 44.0–55.4% before the last layer; Table S13). Self-swaps and the referring word alone stay at 0.6% / 1.8%. Cutting $B$'s name subspace keeps most of the transplant (Qwen3-VL-4B 85.6–89.2% against 92.2–95.8% uncut; Gemma-3-4B 52.4–77.1% against 57.2–91.0%), cutting $B$'s $E$ removes more (56.9–68.3% / 46.4–60.8%); an independent draw of $B$ on Qwen3-VL-4B gives the same ordering (Table S14). On Gemma-3-4B the image and the question share the entity over relative layers 16–24, a more gradual hand-off than on Qwen3-VL-4B.

**Table S13. Transplanting the image tokens' mid-layer states transplants the facts until relative layer 23; from relative layer 24 the question tokens carry them.** Unedited models, recognized Wikipedia entities. The model sees entity $A$ and is asked a template question; at one layer, the hidden states of all image tokens (Image) or of all text tokens after the image (Question) are replaced by those of the same input with entity $B$'s photo (same category, different text answer; images resized to $448 \times 448$ so token counts match). Cells: share of answers that become $B$'s text answer, entity-clustered bootstrap 95% CI. Gemma-3-4B layers are listed at the nearest relative depth. Controls: swapping $A$'s own states (relative layer 18) and swapping only the referring word (“landmark” / “person”) at any of nine layers.

| | Qwen3-VL-4B (98 entities, 167 questions) | | | Gemma-3-4B (98 entities, 166 questions) | |
|---|---|---|---|---|---|
| **Layer** | Image | Question | **Layer** | Image | Question |
| 0 | 98.2 [96.0, 100.0] | 0.6 [0.0, 1.9] | 0 | 98.8 [96.9, 100.0] | 1.8 [0.0, 4.0] |
| 6 | 100.0 [100.0, 100.0] | 0.6 [0.0, 1.9] | 6 | 97.0 [94.2, 99.4] | 1.8 [0.0, 4.0] |
| 12 | 95.2 [92.1, 98.2] | 0.6 [0.0, 1.9] | 11 | 96.4 [93.4, 98.8] | 1.8 [0.0, 4.0] |
| 18 | 93.4 [89.8, 97.0] | 0.6 [0.0, 1.9] | 17 | 68.7 [61.8, 75.6] | 3.6 [1.2, 6.6] |
| 20 | 92.2 [88.3, 95.9] | 0.6 [0.0, 1.9] | 19 | 68.1 [61.4, 75.1] | 3.6 [1.2, 6.5] |
| 22 | 92.2 [88.3, 95.9] | 0.6 [0.0, 1.9] | 21 | 57.2 [50.0, 64.4] | 16.3 [9.8, 23.1] |
| 23 | 81.4 [75.7, 87.1] | 4.2 [1.2, 7.6] | 22 | 52.4 [44.3, 60.1] | 19.3 [12.9, 25.6] |
| 24 | 17.4 [12.0, 23.6] | 59.3 [51.7, 67.5] | 23 | 50.6 [42.4, 58.5] | 24.1 [17.3, 31.1] |
| 25 | 17.4 [12.1, 23.4] | 58.1 [50.3, 65.9] | 24 | 1.8 [0.0, 4.0] | 55.4 [48.5, 62.7] |
| 26 | 4.8 [1.8, 8.2] | 70.7 [63.8, 77.9] | 25 | 1.8 [0.0, 4.0] | 55.4 [48.5, 62.7] |
| 30 | 0.6 [0.0, 1.9] | 72.5 [65.9, 79.2] | 28 | 1.8 [0.0, 4.0] | 47.0 [40.1, 54.0] |
| 35 | 0.6 [0.0, 1.9] | 46.7 [39.5, 54.3] | 33 | 1.8 [0.0, 4.0] | 9.0 [4.9, 13.3] |
| self-swap | 0.6 [0.0, 1.9] | | | 1.8 [0.0, 4.0] | |
| referring word | $\leq 0.6$ | | | $\leq 1.8$ | |

**Table S14. The transplanted state does not need $B$'s name; it needs $B$'s entity directions more.** Image-token transplant as in Table S13, alone or with $B$'s name subspace $N$ cut from relative layer 4 to the last layer, or with $B$'s entity subspace $E$ cut at the mid layers after the swap (up to relative layer 26). Share of answers that become $B$'s (%), entity-clustered bootstrap 95% CI. The second Qwen3-VL-4B row is an independent run with a different draw of $B$.

| **Model** | Layer | Transplant | + cut $B$'s name | + cut $B$'s entity |
| --- | --- | --- | --- | --- |
| Qwen3-VL-4B (167) | 14 | 95.8 [92.8, 98.7] | 89.2 [84.6, 93.7] | 56.9 [49.4, 64.9] |
| | 18 | 93.4 [89.8, 97.0] | 85.6 [80.5, 90.9] | 61.7 [53.8, 69.9] |
| | 22 | 92.2 [88.3, 95.9] | 86.2 [81.3, 91.2] | 68.3 [60.0, 76.0] |
| second draw (184) | 14 | 93.5 [90.0, 96.7] | 78.8 [73.2, 84.6] | 43.5 [35.4, 52.1] |
| | 18 | 88.6 [83.7, 93.1] | 77.7 [72.2, 83.5] | 53.3 [45.5, 61.8] |
| | 22 | 87.5 [83.1, 91.8] | 76.6 [71.1, 82.6] | 52.7 [44.7, 61.6] |
| Gemma-3-4B (166) | 13 | 91.0 [86.7, 95.2] | 77.1 [71.1, 83.1] | 60.8 [52.3, 69.1] |
| | 17 | 68.7 [61.8, 75.6] | 61.4 [53.9, 69.1] | 52.4 [44.1, 60.8] |
| | 21 | 57.2 [50.0, 64.4] | 52.4 [44.5, 60.4] | 46.4 [38.2, 54.7] |

## S2.7 Edited models and IKE look facts up through the same address

After editing, the mid-layer $E$ cut removes most of the I-Port of both address edits and of IKE (Table S15), significantly more than the random and same-category cuts on both models and more than every control on Gemma-3-4B; on Qwen3-VL-4B the cross-category cut also lowers Rep-distill to 23.7% (Holm $p = 0.42$ against $E$; Table S16). The name cut from relative layer 4 lowers naming to at most 1% for every edited model while I-Port stays at 40.1–63.2% / 35.7–38.6% for the address edits and IKE. $E$ marks the address but is not all of it: adding only its component to the unedited model gives 1.3% / 1.4% I-Port, whereas transplanting the whole image-token state carries the facts (Section S2.6).

**Table S15. After editing, cutting the target-entity subspace $E$ in the mid layers removes most of the I-Port gained by both address edits and by IKE, far more than equal-rank random or other-entity cuts; cutting the name subspace $N$ leaves most of it.** I-Port (%) under each cut. $E$/$R$/$O$/$X$/$P$ are cut at all positions of relative layers 12–26 (“early”: 4–11, “late”: 27–last); $N$ (name-token subspace) at relative layers 12–26 (mid), 27–last (late) or 4–last (all). IKE was cut with the $N$ all-layer span only. Main batch.

| **Editor** | none | $E$ early | $E$ | $E$ late | $R$ | $O$ | $X$ | $P$ | $N$ mid | $N$ late | $N$ all |
| --- | --- | --- | --- | --- | --- | --- | --- | --- | --- | --- | --- |
| *Qwen3-VL-4B* | | | | | | | | | | | |
| Unedited | 0.0 | 4.6 | 5.9 | 1.3 | 2.6 | 4.6 | 3.3 | 5.3 | 2.0 | 1.3 | 1.3 |
| FT | 14.5 | 10.5 | 9.9 | 8.6 | 14.5 | 9.2 | 7.2 | 7.9 | 14.5 | 7.2 | 9.2 |
| FT-long | 25.0 | 15.8 | 11.8 | 13.2 | 21.1 | 22.4 | 10.5 | 14.5 | 23.7 | 18.4 | 20.4 |
| CD+Name | 43.4 | 32.9 | 19.7 | 21.1 | 38.8 | 32.9 | 21.7 | 21.7 | 40.8 | 38.8 | 36.8 |
| Read-align | 52.6 | 35.5 | 10.5 | 19.1 | 46.1 | 30.9 | 23.0 | 10.5 | 44.7 | 40.8 | 40.1 |
| Rep-distill | 57.9 | 46.7 | 15.1 | 24.3 | 52.0 | 33.6 | 23.7 | 19.7 | 55.9 | 54.6 | 53.3 |
| IKE | 77.6 | – | 19.1 | – | 73.0 | 55.3 | 40.1 | 20.4 | – | – | 63.2 |
| *Gemma-3-4B* | | | | | | | | | | | |
| Unedited | 0.0 | 0.0 | 1.4 | 1.4 | 0.0 | 2.9 | 4.3 | 0.0 | 0.0 | 1.4 | 1.4 |
| FT | 8.6 | 5.7 | 7.1 | 5.7 | 7.1 | 7.1 | 4.3 | 5.7 | 1.4 | 4.3 | 2.9 |
| FT-long | 8.6 | 7.1 | 5.7 | 7.1 | 10.0 | 7.1 | 7.1 | 7.1 | 5.7 | 4.3 | 0.0 |
| CD+Name | 22.9 | 15.7 | 14.3 | 17.1 | 20.0 | 22.9 | 24.3 | 12.9 | 12.9 | 7.1 | 8.6 |
| Read-align | 58.6 | 41.4 | 8.6 | 35.7 | 51.4 | 52.9 | 52.9 | 7.1 | 44.3 | 42.9 | 37.1 |
| Rep-distill | 45.7 | 40.0 | 15.7 | 35.7 | 47.1 | 40.0 | 45.7 | 18.6 | 41.4 | 41.4 | 35.7 |
| IKE | 58.6 | – | 18.6 | – | 61.4 | 54.3 | 51.4 | 14.3 | – | – | 38.6 |

**Table S16. For both address edits and IKE, the $E$ cut removes more I-Port than the random and same-category cuts on both models, and more than every control on Gemma-3-4B.** Cells: questions right under the control but wrong under $E$, and the reverse; exact McNemar, Holm over all control-vs-$E$ comparisons of each model (including FT, FT-long and CD+Name, whose small I-Port the cuts barely change); stars as in Table S5. Main batch.

| | Qwen3-VL-4B | | | Gemma-3-4B | | |
| --- | --- | --- | --- | --- | --- | --- |
| **Editor** | $R$ vs. $E$ | $O$ vs. $E$ | $X$ vs. $E$ | $R$ vs. $E$ | $O$ vs. $E$ | $X$ vs. $E$ |
| Rep-distill | $60{:}4^{***}$ | $38{:}10^{***}$ | 27:14 | $22{:}0^{***}$ | $17{:}0^{***}$ | $21{:}0^{***}$ |
| Read-align | $58{:}4^{***}$ | $37{:}6^{***}$ | $28{:}9^{*}$ | $30{:}0^{***}$ | $31{:}0^{***}$ | $31{:}0^{***}$ |
| IKE | $87{:}5^{***}$ | $64{:}9^{***}$ | $43{:}11^{***}$ | $31{:}1^{***}$ | $26{:}1^{***}$ | $25{:}2^{***}$ |

Restricting the cut to some positions (Table S17) locates the address. Sparing the generated tokens changes nothing (prompt-only vs. all). In unedited models, cutting $E$ on the image tokens alone lowers recall by 24–27 points against about 5 for $O$, while the text after the image carries no address of its own. In IKE the address sits on the name: cutting $E$ everywhere except the name's tokens leaves IKE where $O$ does, cutting the text that holds the name removes it, and cutting the name's own token directions at every position leaves most of it. After Rep-distill the moved address is held on both the image and the text tokens of Qwen3-VL-4B, so only the prompt-wide cut removes it.

**Table S17. The cut does not act through the generated tokens; the address sits on the image tokens in unedited models and on the name in IKE.** $E$ (or the same-category control $O$) projected out at relative layers 12–26 only at the listed positions: all (as in the main text), the prompt but not the generated tokens, the image tokens, the text after the image, or (IKE) every prompt position except the new name's tokens. Unedited: factual recall on recognized entities (Qwen3-VL-4B / Gemma-3-4B). Edited: I-Port of Rep-distill and IKE on the first 40 / 20 edits. $N$: the name's token directions at all positions from relative layer 4.

| **Cut** | all | prompt | image | text | all but name | $N$ |
| --- | --- | --- | --- | --- | --- | --- |
| *Qwen3-VL-4B, unedited (109 entities): factual recall* | | | | | | |
| $E$ | 45.6 | 46.4 | 68.8 | 93.2 | – | 86.8 |
| $O$ | 70.8 | 71.6 | 92.8 | 97.6 | – | |
| *Qwen3-VL-4B, Rep-distill (40 edits, 29 I-Port questions; no cut 65.5)* | | | | | | |
| $E$ | 20.7 | 24.1 | 62.1 | 62.1 | – | 55.2 |
| $O$ | 48.3 | 48.3 | 62.1 | 58.6 | – | |
| *Qwen3-VL-4B, IKE (40 edits, 29 I-Port questions; no cut 86.2)* | | | | | | |
| $E$ | 13.8 | 20.7 | 89.7 | 20.7 | 62.1 | 69.0 |
| $O$ | 58.6 | 58.6 | 86.2 | 72.4 | 65.5 | |
| *Gemma-3-4B, unedited (112 entities): factual recall* | | | | | | |
| $E$ | 57.0 | 62.1 | 67.7 | 91.5 | – | 75.3 |
| $O$ | 88.5 | 89.8 | 93.2 | 97.9 | – | |
| *Gemma-3-4B, Rep-distill (20 edits, 11 I-Port questions; no cut 36.4)* | | | | | | |
| $E$ | 0.0 | 0.0 | 9.1 | 27.3 | – | 36.4 |
| $O$ | 36.4 | 36.4 | 36.4 | 45.5 | – | |
| *Gemma-3-4B, IKE (20 edits, 11 I-Port questions; no cut 36.4)* | | | | | | |
| $E$ | 9.1 | 9.1 | 54.5 | 0.0 | 36.4 | 45.5 |
| $O$ | 36.4 | 36.4 | 36.4 | 27.3 | 27.3 | |

## S2.8 I-Port follows the lower LoRA half; the name can be written in either

The address edits' lower halves alone keep 45.7–58.6% I-Port and their upper halves 0.0–4.6% (Table S18), although Rep-distill's upper half is a large update (norm 3.65 / 4.65, against 2.03 / 1.30 for FT's lower half and 1.28 / 0.79 for its upper half). FT writes the name in either half without moving I-Port, and grafting it onto an address edit's lower half leaves I-Port unchanged (interaction within 2.6 points of zero).

**Table S18. Address edits keep all their I-Port in the LoRA layers up to relative layer 26; FT writes the name in either half; grafting FT's upper half onto an address edit's lower half adds naming and leaves I-Port unchanged.** Rel / I-Port (%) with one half of each edit's LoRA kept, or halves of two editors combined. Last rows: I-Port interaction of the graft, combined $-$ (lower alone $+$ upper alone), per edit with 95% CI. Main batch.

| | Qwen3-VL-4B | | Gemma-3-4B | |
| --- | --- | --- | --- | --- |
| **LoRA layers used** | Rel | I-Port | Rel | I-Port |
| Rep-distill $\leq 26$ only | 15.0 | 55.3 | 15.0 | 45.7 |
| Rep-distill $> 26$ only | 1.5 | 4.6 | 2.0 | 0.0 |
| Read-align $\leq 26$ only | 20.5 | 52.6 | 28.0 | 58.6 |
| Read-align $> 26$ only | 0.0 | 0.0 | 0.0 | 0.0 |
| FT $\leq 26$ only | 38.0 | 9.2 | 72.0 | 5.7 |
| FT $> 26$ only | 38.5 | 2.6 | 10.0 | 1.4 |
| Rep-distill $\leq 26$ + FT $> 26$ | 38.0 | 59.9 | 28.0 | 45.7 |
| Read-align $\leq 26$ + FT $> 26$ | 50.0 | 52.6 | 46.0 | 58.6 |
| FT $\leq 26$ + Rep-distill $> 26$ | 42.0 | 13.2 | 77.0 | 7.1 |
| Interaction, Rep-distill graft | $+2.0$ [$-2.6$, $+7.2$] | | $-1.4$ [$-4.3$, $+0.0$] | |
| Interaction, Read-align graft | $-2.6$ [$-6.6$, $+1.3$] | | $-1.4$ [$-4.3$, $+0.0$] | |

## S2.9 Name supervision installs an image-free name prior and loosens its key

Every name-supervised editor raises the new name's log-probability on a solid-gray image far above the unedited model, while Rep-distill leaves it unchanged on Qwen3-VL-4B ($-4.81$ vs. $-4.65$) and both address edits stay below every name-supervised editor (Table S19). On Qwen3-VL-4B NameSp follows this prior in rank, with one swap between CD+Name and FT-long. Adding the name loss to a fixed Read-align raises Rel, NameSp and FactSp monotonically while I-Port stays at 62.1–72.4% (Table S20). The same holds with the name loss removed rather than added: context distillation from the same in-context teacher without its name loss answers as many I-Port questions as CD+Name ($-3.3$ and $0.0$ points, n.s.), while Rel falls to 32.0% / 7.0% and NameSp to 10.2% / 2.6% (Table S21). What separates Rep-distill from CD+Name is where it distills the teacher, at the mid-layer state rather than at the output, not the missing name loss.

**Table S19. Before editing the model sees the old entity; name supervision installs a name prior that fires on a blank image, address edits do not.** 10-way: share of edits where the candidate with the highest log-probability on the edit image is the new name (New) or the entity the unedited model names (Old); candidates are these two plus eight same-category names. Mean log-probability of the new name on a solid-gray image with the edit question, with no image ("Name a famous {category}."), and on the edit image. NameSp from Table S3/S4.

| | 10-way choice (%) | | log-prob of new name | | | |
|---|---|---|---|---|---|---|
| **Editor** | New | Old | gray image | no image | edit image | NameSp |
| *Qwen3-VL-4B* | | | | | | |
| Unedited | 3.0 | 87.5 | $-4.65$ | $-7.09$ | $-7.92$ | 0.4 |
| FT | 100.0 | 0.0 | $-1.71$ | $-4.61$ | $-0.02$ | 15.0 |
| FT-long | 100.0 | 0.0 | $-0.77$ | $-0.82$ | $-0.00$ | 84.0 |
| CD+Name | 100.0 | 0.0 | $-0.66$ | $-2.53$ | $-0.01$ | 45.7 |
| Read-align | 45.0 | 42.5 | $-3.89$ | $-5.56$ | $-4.71$ | 5.2 |
| Rep-distill | 38.5 | 52.5 | $-4.81$ | $-6.25$ | $-5.46$ | 1.6 |
| *Gemma-3-4B* | | | | | | |
| Unedited | 0.0 | 100.0 | $-7.59$ | $-20.03$ | $-14.41$ | 1.2 |
| FT | 100.0 | 0.0 | $-2.73$ | $-13.48$ | $-0.01$ | 9.6 |
| FT-long | 100.0 | 0.0 | $-0.22$ | $-2.03$ | $-0.00$ | 72.7 |
| CD+Name | 100.0 | 0.0 | $-0.89$ | $-6.58$ | $-0.01$ | 34.1 |
| Read-align | 65.0 | 29.0 | $-4.19$ | $-10.88$ | $-3.66$ | 12.0 |
| Rep-distill | 32.0 | 68.0 | $-5.28$ | $-16.06$ | $-9.27$ | 2.4 |

**Table S20. Adding name supervision to a fixed address edit raises Rel and spillover monotonically while I-Port stays within 62–72%.** Qwen3-VL-4B, 40 edits (29 I-Port questions, 169 neighbour probes): Read-align with the name cross-entropy pushed below a stopping threshold (none, 1.0, 0.3, 0.05 = Read-align + plain name loss).

| **Name loss stopped at** | Rel | I-Gen | M-Loc | T-Loc | Port | I-Port | Photo | 2-hop | NameSp | FactSp |
|---|---|---|---|---|---|---|---|---|---|---|
| Unedited | 0.0 | 0.0 | 100.0 | 100.0 | 27.5 | 0.0 | 10.3 | 28.2 | 1.2 | 0.0 |
| no name loss (Read-align) | 25.0 | 20.0 | 79.5 | 95.3 | 70.0 | 62.1 | 48.3 | 35.9 | 10.1 | 7.1 |
| 1.0 | 77.5 | 67.5 | 56.3 | 85.4 | 75.0 | 72.4 | 65.5 | 33.3 | 16.6 | 9.5 |
| 0.3 | 97.5 | 92.5 | 56.3 | 85.5 | 67.5 | 62.1 | 58.6 | 33.3 | 32.5 | 12.4 |
| 0.05 (full) | 100.0 | 97.5 | 53.0 | 84.8 | 72.5 | 69.0 | 58.6 | 30.8 | 41.4 | 14.8 |

**Table S21. Dropping the name loss from context distillation does not raise I-Port; the name loss buys Rel and spillover.** CD+Name and the same context distillation without its name loss, on the edits of Table S3 (I-Port questions 152 / 70). Paired I-Port difference (no name loss $-$ CD+Name): $-3.3$ $[-9.9, 3.3]$, $p = 0.42$ (Qwen3-VL-4B); $0.0$ $[-8.6, 8.6]$, $p = 1$ (Gemma-3-4B). Run in a separate software environment.

| **Editor** | Rel | I-Gen | M-Loc | Port | I-Port | Photo | 2-hop | NameSp | FactSp |
|---|---|---|---|---|---|---|---|---|---|
| *Qwen3-VL-4B* | | | | | | | | | |
| CD+Name | 100.0 | 97.5 | 69.2 | 53.5 | 42.1 | 44.7 | 30.1 | 47.0 | 12.1 |
| CD, no name loss | 32.0 | 25.5 | 80.8 | 51.5 | 38.8 | 37.5 | 35.2 | 10.2 | 10.5 |
| *Gemma-3-4B* | | | | | | | | | |
| CD+Name | 100.0 | 94.0 | 69.2 | 38.0 | 18.6 | 18.6 | 26.0 | 37.2 | 7.7 |
| CD, no name loss | 7.0 | 3.0 | 77.7 | 40.0 | 18.6 | 11.4 | 26.0 | 2.6 | 7.7 |

**Table S22. Reading the name out through the address gate reaches 100% Rel with a fraction of the spillover and locality cost of the same name loss without the gate.** [§]Trained without the keep term (Section S1.4).

| **Editor** | Rel | I-Gen | M-Loc | T-Loc | Port | I-Port | Photo | 2-hop | NameSp | FactSp |
|---|---|---|---|---|---|---|---|---|---|---|
| *Qwen3-VL-4B* (152 I-Port questions, 832 probes) | | | | | | | | | | |
| Read-align | 20.5 | 17.5 | 83.1 | 95.3 | 61.5 | 52.6 | 42.1 | 29.0 | 5.2 | 8.1 |
| Read-align + gated read-out | 100.0 | 68.5 | 79.8 | 95.3 | 57.5 | 50.0 | 42.1 | 27.5 | 6.6 | 8.1 |
| Read-align + plain name loss | 100.0 | 96.0 | 59.6 | 89.3 | 65.5 | 59.9 | 55.3 | 26.9 | 39.1 | 14.3 |
| *Gemma-3-4B* (70 I-Port questions, 417 probes) | | | | | | | | | | |
| Read-align | 27.0 | 22.0 | 68.5 | 87.6 | 59.0 | 57.1 | 44.3 | 22.9 | 11.8 | 13.4 |
| Read-align + gated read-out[§] | 100.0 | 81.0 | 64.1 | 87.6 | 48.0 | 45.7 | 40.0 | 21.9 | 24.9 | 13.9 |
| Read-align + plain name loss | 100.0 | 97.0 | 56.5 | 79.5 | 42.0 | 35.7 | 30.0 | 17.7 | 48.4 | 13.7 |

## S2.10 The address gate removes most of the spillover of the name loss

On the same Read-align edits, the gated read-out reaches 100% Rel with NameSp 6.6% / 24.9% and M-Loc 79.8% / 64.1%, the ungated name loss with 39.1% / 48.4% and 59.6% / 56.5% (Table S22).

# S3 Supplementary Information

## S3.1 Decoding

All generations are greedy (no sampling), at most 24 new tokens (60 for the name-first prompt and up to $27 \times 12 + 20$ for CD+Name question generation), through each model's own chat template with a single user turn: the image (if any) followed by the text. Every evaluation question carries the suffix “*Answer with a short phrase only.*”. Log-probability scores (10-way choice, name prior) are mean token log-probabilities of the candidate under teacher forcing after the same prompt.

## S3.2 Prompt templates

{category} is the category word of the edit, {name} the target name.

- **Edit (Rel), I-Gen, portability, locality**: the VLKEB question as given, plus the answer suffix.
- **Told-name prompt** (selection, Rep-distill teacher, CD+Name teacher, sufficiency): “*The {category} in the picture is {name}.* ” before the question.
- **Name-first**: the question followed by “*First name what is shown in the image, then answer. Format: Entity: <name>; Answer: <short answer>*”.
- **Bridge phrases** (Read-align, address gate): “*The {category} in this image*”, “*This {category}*”, “*the {category} shown in the picture*”, directly after the image in the user turn, no assistant header. Read-align target: “*This is about {name}*” (text only).
- **Rep-distill requests** (24, each followed by the answer suffix): Describe this {c}. / Tell me about this {c}. / What is this {c}? / What do you know about this {c}? / Give a short overview of the {c} in the image. / What can you say about the {c} shown here? / Summarize what this {c} is. / Introduce the {c} in this picture. / What should I know about this {c}? / Explain what the {c} in the photo is. / Share some background on this {c}. / What is notable about this {c}? / Talk about the {c} you see. / Who or what is this {c}? / Provide some information on this {c}. / What kind of {c} is this, specifically? / Characterize the {c} in the image. / Give me context about this {c}. / What is interesting about the {c} pictured? / Identify and describe this {c}. / Write one sentence about this {c}. / What is the {c} in the image known as? / Tell me something about the pictured {c}. / Describe the {c} in detail.
- **Read-out keep questions**: 8 1-hop questions of other same-category edits, plus “*What is this {category} known for?*”, “*Where is this {category} located?*”, “*Describe this {category} briefly.*”.
- **CD+Name question generation** (text only): “*List 12 short factual questions about {name} ({category}). Each question must mention {name} by name and be answerable in a few words. One question per line, numbered.*”; if fewer than three questions parse: “*Write 12 different questions about {name} ({category}). Every line must be a question that ends with a question mark and contains the words ”{name}”. Example: What year was {name} born?*”.

- **Unedited-model cuts**: naming “*What is the name of this {landmark, person}?*”; landmark questions “*In which city is this landmark located?*”, “*In which country is this landmark located?*”, “*In what year was this landmark completed?*”; person questions “*What is the nationality of this person?*”, “*What is the occupation of this person?*”, “*In what year was this person born?*”; the gold answer comes from the same question with “this landmark”/“this person” replaced by the entity’s name, without the image.


\end{document}